\documentclass[journal,twoside,web]{ieeecolor}
\usepackage[T1]{fontenc}
\usepackage{generic}
\usepackage{cite}
\usepackage{amsmath,amssymb,amsfonts}
\usepackage{algorithmic}
\usepackage{graphicx}
\usepackage{algorithm,algorithmic}
\usepackage{hyperref}
\hypersetup{hidelinks}
\usepackage{textcomp}

\usepackage{amsfonts}
\usepackage{algorithmic}
\usepackage{graphicx}
\usepackage{textcomp}
\usepackage{booktabs}
\usepackage{multirow}
\let\labelindent\relax
\usepackage{enumitem}
\usepackage{makecell}
 
\usepackage{cleveref}
\usepackage{colortbl}
\usepackage[table]{xcolor}
\usepackage{pifont} 

\def \eg {\emph{e.g.}}
\def \ie {\emph{i.e.}}

\newcommand{\red}[1]{\textcolor{red}{#1}}

\def\bm#1{\textbf{\em #1}} 

\def\BibTeX{{\rm B\kern-.05em{\sc i\kern-.025em b}\kern-.08em
    T\kern-.1667em\lower.7ex\hbox{E}\kern-.125emX}}
\begin{document}
\title{Shape-and-Boundary-Aware Mamba with Multi-Phase Dynamic Scanning for Diffuse Chorioretinal Atrophy Lesion Segmentation}

\author{
Yancheng~Mo,
Jialu Zhang,
Hao Wu,
Wentao He,
Jianfeng Ren,~\IEEEmembership{Senior Member, ~IEEE,} 
Yan Li,
Heng Li~\IEEEmembership{Senior Member, ~IEEE} ,
Xingyue Wang,
Xiaoqing Zhang,
Jiang Liu, ~\IEEEmembership{Senior Member, ~IEEE} 
\thanks{This work was supported in part by National Key R\&D Program of China (Grant No.2024YFC2510800), National Natural Science Foundation of China (Grant No.62602659), and Shenzhen Medical Research Fund (Grant No.D2402014). (Yancheng Mo, Jialu~Zhang, and Hao~Wu contributed equally to this work.) (Corresponding authors: 
Xiaoqing Zhang and Jiang Liu )}\thanks{Yancheng Mo, Jialu~Zhang, Xingyue Wang, and Jiang Liu are with the Research Institute of Trustworthy Autonomous Systems and the Department of Computer Science and Engineering, Southern University of Science and Technology, Shenzhen, 518055, China.
}
\thanks{Yan~Li and Hao~Wu are with the National Engineering Research Center of Ophthalmology and Optometry and the State Key Laboratory of Ophthalmology, Optometry and Visual Science, Eye Hospital, Wenzhou Medical University, Wenzhou 325027, China. }
\thanks{Jianfeng Ren is with the School of Computer Science, University of Nottingham Ningbo China, Ningbo 315100, China.}
\thanks{Wentao He is with the Faculty of Electrical Engineering and Computer Science, Ningbo University, Ningbo 315211, China.}
\thanks{Heng Li is with the Faculty of Biomedical Engineering, Shenzhen University of Advanced Technology, Shenzhen, China.}
\thanks{Xiaoqing Zhang is  with the Center for High-Performance Computing and the Shenzhen Key Laboratory of Intelligent Bioinformatics, Shenzhen Institute of Advanced Technology, Chinese Academy of Sciences, Shenzhen 518055, China.
}
\thanks{Jiang Liu  is also with the University of Nottingham Ningbo China, Ningbo 315100, China; the Changchun University, Jilin 130022, China; and the National Engineering Research Center of Ophthalmology and Optometry and the State Key Laboratory of Ophthalmology, Optometry and Visual Science, Eye Hospital, Wenzhou Medical University, Wenzhou 325027, China.}
}

\maketitle

\begin{abstract}
Accurate and reliable segmentation of diffuse chorioretinal atrophy (DCA) lesions from fundus images is crucial for the diagnosis and progression tracking of myopic maculopathy. However, the uncertain shapes intertwined with ambiguous boundaries of DCA lesions present significant challenges for mainstream deep segmentation networks, \eg, Transformer-based architectures. To address these two challenges, this paper proposes a novel Shape-and-Boundary-Aware Mamba (\textbf{SBA-Mamba}) network to segment DCA lesions precisely and reliably from the perspective of multi-phase dynamic scanning. Specifically, a Spatial-Semantic-Guided Dynamic Scanning (\textbf{SGDS}) module is introduced to effectively capture uncertain shape context via adaptive multi-phase scan adjustments and multi-phase patch ensembles. Additionally, within each scanning phase of SGDS, a Dual-Semantic-Guided Scanning (\textbf{DSGS}) block is designed to distinguish ambiguous boundary context by exploiting the potential of global and pixel-wise semantics. Moreover, the lack of publicly available datasets hinders the development of DCA lesion segmentation methods. Therefore, we construct a publicly available FundusDCA dataset to advance the research of DCA lesion segmentation field. Experimental results on the FundusDCA dataset and two other accessible lesion segmentation benchmarks manifest that our SBA-Mamba performs better than state-of-the-art deep segmentation networks in terms of lesion segmentation and trustworthiness metrics.
\end{abstract}

\begin{IEEEkeywords}
Diffuse chorioretinal atrophy lesion segmentation; dynamic
scanning; Shape-and-Boundary-Aware Mamba 
\end{IEEEkeywords}

\section{Introduction}
\label{sec:introduction}
\begin{figure*}
\centerline{
\includegraphics[width=\linewidth]{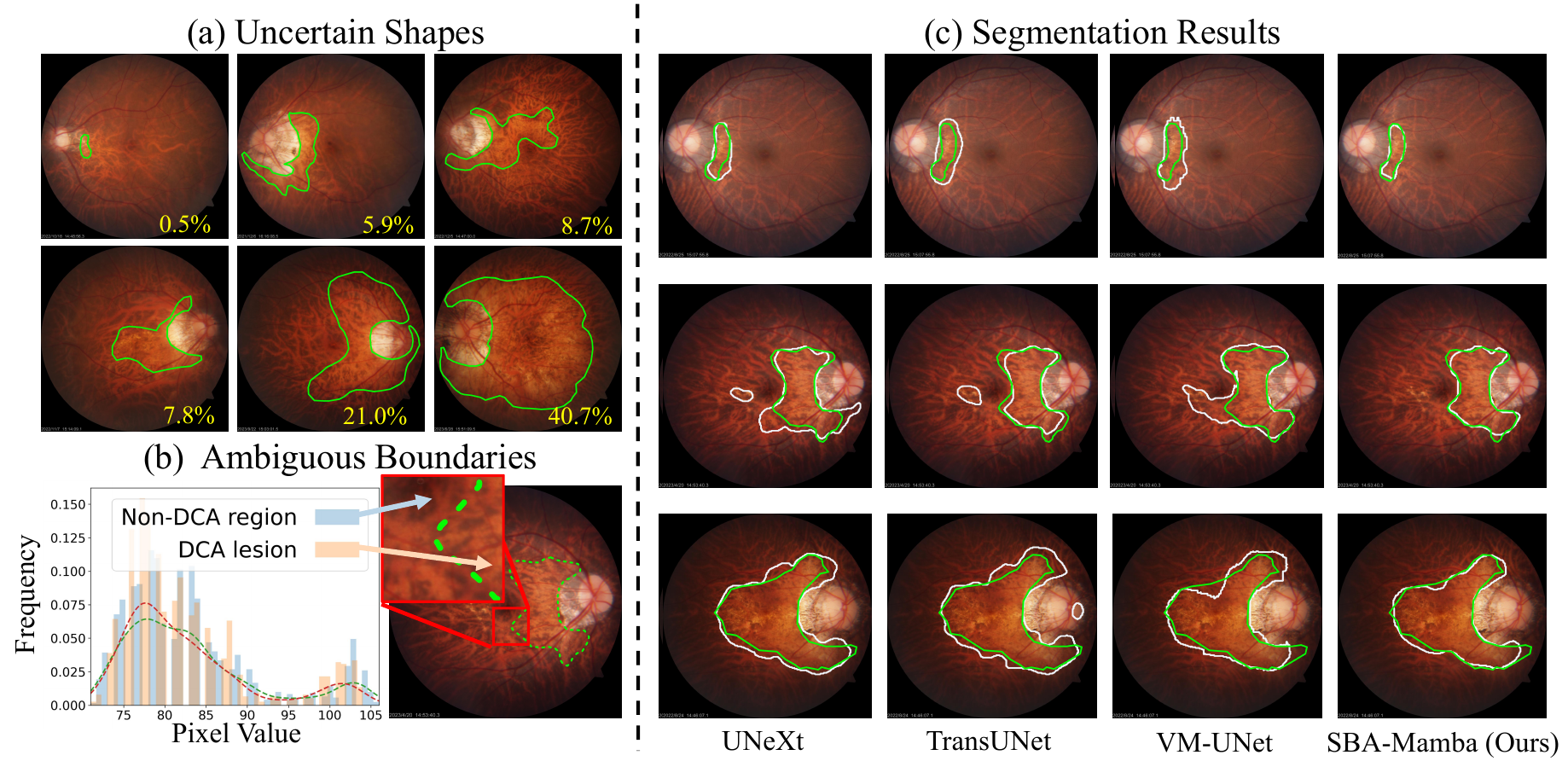}}
\caption{Two main challenges of DCA lesion segmentation. 
{(a) \textbf{Uncertain Shapes}: DCA lesions exhibit considerable variations in size and geometry. Percentages indicate lesion-to-image area ratios. 
(b) \textbf{Ambiguous Boundaries}: Near DCA lesion boundaries, the pixel-value distributions of adjacent lesion and non-lesion regions overlap substantially.} 
(c) Comparison of DCA lesion segmentation results between SBA-Mamba and three representative deep networks: UNeXt, TransUNet, and VM-UNet. Green and white contours denote ground-truth and predicted lesion boundaries, respectively. SBA-Mamba provides more accurate and reliable delineation of DCA lesions.
}
\label{fig:intro_viz}
\end{figure*}

Myopic maculopathy (MM) is a common complication of high myopia and a leading cause of vision impairment and irreversible blindness~\cite{ruiz2019myopic}. 
Diffuse chorioretinal atrophy (DCA), as a common fundus manifestation of MM, plays a critical role in its diagnosis and progression assessment~\cite{niu2024novel}. 
In fundus images, DCA lesions typically appear in the posterior pole of the eyeball as yellow-white regions with uncertain shapes and ambiguous boundaries, often accompanied by blurred choroidal vessels in
the atrophic areas~\cite{DCA_appearance, DCA_appearance_beijing}, as illustrated in Fig.~\ref{fig:intro_viz}. 
{Here, uncertain shapes refer to substantial variations in lesion size and geometry across fundus images, as shown in Fig.~\ref{fig:intro_viz}(a). Ambiguous boundaries are characterized by considerable overlap between the pixel-value distributions of DCA lesions and adjacent non-DCA regions near lesion margins, as illustrated in Fig.~\ref{fig:intro_viz}(b).}
To keep clinicians and patients aware of MM progression and facilitate timely treatment, there is an urgent need to develop artificial intelligence (AI)-assisted techniques for accurate and reliable DCA lesion segmentation based on fundus images.

Over the past years, fully convolutional neural networks (FCNs), ranging from U-Net ~\cite{ronneberger2015unet} to UNeXt~\cite{valanarasu2022unext}, have greatly advanced medical image segmentation. However, due to the intrinsic locality of convolutional operations, FCNs typically suffer from limited receptive fields, which restrict their ability to capture complex shape contexts characterized by diverse geometric and size variations \cite{TBConvL-Net_CNNTrans, TMI_24_ExplicitShapePriors}. Transformer-based networks alleviate this limitation by modeling long-range dependencies through self-attention mechanisms~\cite{chen2024transunet,valanarasu2021medT,Cao_2023_swinunet,wang2023xbound}. Nevertheless, they often introduce redundant positional biases~\cite{ViTAE_InductiveBias}, which can impair precise lesion segmentation, especially in cases with ambiguous boundaries.
More recently, State Space Models (SSMs), also known as Mamba-based models, have emerged as computationally efficient alternatives for modeling long-range dependencies~\cite {ruan2024vm,liu2024vmamba,gu2024mamba}. However, these methods typically rely on static and predefined scanning trajectories (e.g., raster or cross-scanning) to serialize 2D feature maps. This rigid 1D traversal strategy is not well-suited to irregular lesion shapes and may disrupt the inherent 2D topological continuity, limiting its ability to adaptively capture complex spatial distributions~\cite{1D_Scan_irregular_shape, xiao2024grootvl}. In addition, information decay during long-sequence propagation progressively diminishes interactions between distant patches, restricting the aggregation of essential long-range cues~\cite{shi2024multi,guo2025mambairv2}. Here, we suggest that Mamba-based models still struggle to capture the comprehensive context of uncertain shapes and ambiguous boundaries. Moreover,
Fig.~\ref{fig:intro_viz} presents DCA lesion segmentation results generated by the three representative deep segmentation networks, \ie, UNeXt~\cite{valanarasu2022unext}, TransUNet~\cite{chen2024transunet}, and VM-UNet~\cite{ruan2024vm}. Notably, we observe that all three deep segmentation networks fail to effectively segment DCA lesions with large geometric and scale variations and blurred boundaries, yielding overconfident yet inaccurate predictions that raise trustworthy concerns in clinical ophthalmic diagnosis that has not been studied.

To tackle these challenges, we propose a novel Shape-and-Boundary-Aware Mamba (SBA-Mamba) for accurate and reliable DCA lesion segmentation from the perspective of multi-phase dynamic scanning. 
As presented in Fig. ~\ref{fig:overview}, SBA-Mamba introduces a Spatial-Semantic-Guided Dynamic Scanning (SGDS) module to effectively capture uncertain shape contexts through a multi-phase dynamic scanning manner instead of the conventional static scanning strategy. 
SGDS consists of an adaptive multi-phase scan adjustment method to construct long-range interactions between distant patches dynamically conditioned on the evolving spatial-semantic context, along with a multi-phase patch ensemble that integrates tokens from all phases to retain the inherent 2D topological continuity.
Specifically, in each scanning phase of SGDS, we develop a well-designed Dual-Semantic-Guided Scanning (DSGS) block to emphasize ambiguous boundaries of DCA lesions by fully leveraging the merits of global and pixel-wise semantics with the aid of attention design.

Existing fundus-based segmentation benchmarks for pathologic myopia include MM, primarily focusing on patchy retinal atrophy and retinal detachment region segmentation~\cite{fu_2019_PALM, hemelings2021pathological}.  To the best of our knowledge, there is no publicly available, expert-annotated fundus dataset dedicated to DCA lesion segmentation of MM. This limitation significantly impedes the development and validation of automated DCA segmentation techniques for MM diagnosis. To bridge this gap, we construct a FundusDCA, a publicly accessible benchmark dataset that focuses on DCA lesion segmentation of MM. It consists of $269$ authentic fundus images collected from distinct eyes spanning diverse progression stages. All DCA lesions are carefully annotated by three experienced clinicians. Importantly, FundusDCA reflects the inherent complexities of the DCA lesions: the annotated areas vary largely in size, ranging from $0.51\%$ to $40.7\%$ of the total fundus image, and are coupled with large geometric variations and ambiguous boundaries.
All in all, our contributions can be summarized as follows:
\begin{enumerate}
    \item We develop a novel Shape-and-Boundary-Aware Mamba (SBA-Mamba) for accurately and reliably segmenting DCA lesions with uncertain shapes and ambiguous boundaries from the perspective of multi-phase dynamic scanning.
    
    \item We propose an SGDS module to capture complex shape contexts based on a sequential adaptive scanning path adjustment method across scanning phases and multi-phase patch ensembles. Within each phase, a DSGS block is introduced to integrate global and pixel-wise semantics to enhance the boundary awareness of lesion features. 
    
    \item We construct FundusDCA, the first publicly available fundus-based benchmark dataset with precise manual annotations of DCA lesions, to advance research in this field.
    
    \item Extensive experiments on FundusDCA and two publicly available lesion segmentation benchmarks demonstrate the consistent superiority of SBA-Mamba over state-of-the-art deep segmentation networks in segmentation accuracy and trustworthiness, {as well as the effectiveness and plug-and-play compatibility of SGDS and DSGS.}

\end{enumerate}

\section{Related Work}

\subsection{FCNs and Transformer-based Networks for Medical Image Segmentation}
Over the past ten years, FCNs have become the mainstream deep medical image segmentation techniques by following the U-shape design and have achieved promising results~\cite{valanarasu2022unext,li2024wsrfnet,wang2023xbound,chen2024transunet,10871930,yang2025structural,11186285}. For example, UNet++~\cite{zhou2018unet++} utilized massive nested, dense skip pathways to distinguish boundaries between target regions and non-target regions. 
AAU-Net~\cite{AAU-Net} applies a hybrid adaptive attention module to guide UNet to focus on blurred boundaries of target lesions. 
ESKNet~\cite{chen2024esknet} utilizes an enhanced adaptive selection kernel convolution operator to construct U-shape deep segmentation network to learn variable tumor shape representations,
However, those FCNs adopt convolution operators with small receptive field sizes, which often have difficulty in segmenting targeted lesions with uncertain shapes.

Moreover, Transformer-based networks can mitigate the issue of uncertain shape context learning through long-range dependency modeling and have achieved excellent medical image segmentation
performance~\cite{zhu_2024_CNNTrans,Cao_2023_swinunet}.
TransUNet~\cite{chen2024transunet} introduces Transformer blocks to replace convolutional layers at the encoder for better learning of global context. 
Swin-Unet~\cite{Cao_2023_swinunet} adopts a hierarchical Vision Transformer that computes self-attention within shifted local windows, progressively enlarging the receptive field. 
However, redundant positional biases limit Transformer-based models in emphasizing ambiguous boundaries~\cite{ViTAE_InductiveBias, He_2023_H2Former}. To address this, XBound-Former~\cite{wang2023xbound} introduces a cross-scale Transformer with boundary priors for lesion segmentation, but it still struggles with low-contrast boundaries and relies on computationally heavy cross-scale fusions. 
{More recently, segmentation foundation models have leveraged large-scale pretraining to support generalizable and promptable image segmentation. The Segment Anything Model (SAM)~\cite{SAM} integrates an image encoder, a prompt encoder, and a mask decoder for promptable segmentation. MedSAM~\cite{ma2024medSAM} adapts SAM to medical images through fine-tuning on large-scale medical image--mask pairs. SAM2~\cite{ICLR2025_SAM2} introduces a streaming memory mechanism to support promptable segmentation in both images and videos.}
Despite these advances, accurate and reliable segmentation of DCA lesions with uncertain shapes and ambiguous boundaries remains challenging.

\subsection{
Mamba-based Models for Medical Image Segmentation}
Recently, Mamba-based models have emerged as promising alternatives to Transformer-based networks for vision tasks requiring long-range dependency modeling~\cite{guo2025mambairv2,gui_2025_s3mamba,yang2024plainmamba}. 
VMamba~\cite{liu2024vmamba} employs a four-way scanning strategy to convert 2D images into 1D patch sequences and then processes patches sequentially through a selective state space model (SSM). 
VM-UNet~\cite{ruan2024vm} is a visual Mamba-based UNet by stacking SSM to a U-shape deep segmentation architecture.
Following them, S$^{3}$-Mamba~\cite{gui_2025_s3mamba} applies an Enhanced Visual State Space block to focus on small lesions via a multi-scale attention mechanism. 
LocalMamba~\cite{huang2024localmamba} utilizes the selective window scanning to limit its propagation range within a local window. 
However, due to their reliance on fixed scanning strategies, these Mamba-based models cannot adaptively model spatial dependencies in an input-dependent manner and are incapable of effectively capturing complex spatial distributions~\cite {Zhu_2025TMI_CCViM,guo2025mambairv2}.
To address these two issues, several adaptive scanning strategies have been proposed to adjust scan paths according to the input patch sequences. GrootVL~\cite{xiao2024grootvl} dynamically constructs a tree-structured scan path based on local feature similarity to encode spatial and semantic information into a tree graph. 
{Switch-UMamba~\cite{zhang2026switch} introduces a Mixture-of-Scans mechanism that utilizes a router to select scanning policies from a manually predefined set for each input and aggregate their output features using routing weights.}
DefMamba~\cite{Liu_2025_DefMamba} proposes a deformable scan adaptation network; however, its scanning strategy remains constrained by geometric raster priors, limiting its ability to model global spatial relationships. Moreover, we observe that these methods may disrupt 2D topological continuity or weaken interactions between distant patches due to information decay, leading to poor DCA lesion segmentation and trustworthiness estimation performance. In contrast to previous efforts, this paper proposes a novel SBA-Mamba, which adopts a multi-phase dynamic scanning strategy to achieve accurate and reliable segmentation of DCA lesions with irregular shapes and ambiguous boundaries.

\begin{figure*}[ht]	
\centerline{\includegraphics[width=1\textwidth]{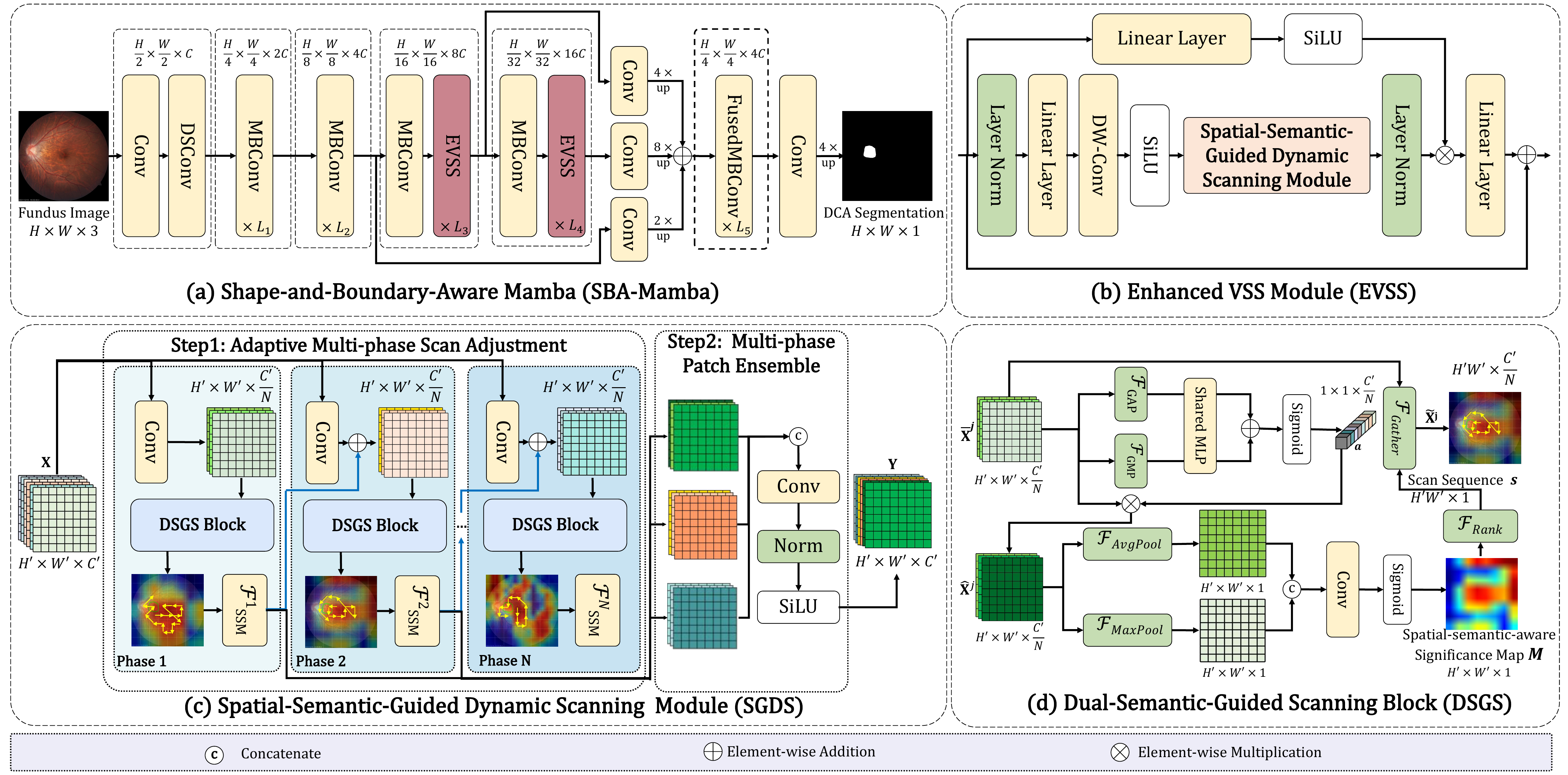}}
    \caption{(a) Overview of our SBA-Mamba.
    (b) Enhanced VSS Block with SGDS modules.
    (c) Proposed Spatial-Semantic-Guided Dynamic Scanning (SGDS) module captures complex shape contexts via adaptive multi-phase scanning. (d) The proposed Dual-Semantic-Guided Scanning (DSGS) block integrates discriminative global and pixel-wise semantics to resolve boundary ambiguities. Features are aggregated along the yellow arrows toward the white-boxed patch.} 
    \label{fig:overview}
\end{figure*}

\section{Methodology}

\subsection{Overview of SBA-Mamba}

In this paper, we propose a novel Shape-and-Boundary-Aware Mamba (SBA-Mamba) for accurate and reliable DCA lesion segmentation from fundus images, as shown in Fig. ~\ref{fig:overview}(a). Following \cite{cai2023efficientvit}, our proposed SBA-Mamba integrates convolution, spatial-channel attention, and SSMs with competitive computational overhead. {This architecture enables efficient extraction and fusion of multi-scale features, providing complementary local details and global context for DCA lesion segmentation.}  Specifically, given an input fundus image $\mathbb{I} \in \mathbb{R}^{H \times W \times 3}$ ($H$, $W$, and $3$ denote the height, width, and channel number),  a standard convolution layer, a depthwise separable convolution (DSConv) layer, and $L_1$ and $L_2$ mobile inverted bottleneck convolution (MBConv) layers are first employed to extract local context efficiently, where $L_1$ and $L_2$ denote the numbers of MBConv layers in the first two encoder stages. Here, 
MBConv is a combination of two pointwise convolutional layers and a DSConv layer, which is able to learn local context and enhance context diversity in a lightweight manner.  
Next, $L_3$ and $L_4$ Enhanced Visual State Space (EVSS) blocks are designed to capture the uncertain shape and ambiguous boundary context of DCA lesions effectively. Similarly, $L_3$ and $L_4$ denote the number of EVSS blocks at the other two encoder stages. Then, a group pyramid upsampling block fuses multi-scale features from MBConv and EVSS blocks via skip connections to enhance boundary and shape representations. Finally, $L_5$ MBConv layers and a standard convolution layer generate the DCA lesion segmentation map.

Fig.~\ref{fig:overview}(b) illustrates the EVSS block, which takes intermediate feature maps as the input, which is processed by a layer normalization (LN) operator, a depthwise convolution (DW-Conv) operator, and a SiLU activation function; Next, a spatial-semantic-guided dynamic scanning (SGDS) module is employed to capture informative local and global context, which is followed by an LN operator to normalize context. 
Additionally, a gating mechanism with an element-wise multiplication operator is utilized to emphasize informative context generated by SGDS through the combination of a linear layer and a sigmoid linear unit (SiLU) for obtaining enhanced context.
Then, a linear layer is applied to model dependencies among the enhanced context. Finally, we fuse enhanced context and input context via a residual connection to produce the augmented feature maps.

\subsection{Spatial-Semantic-Guided Dynamic Scanning Module}
\label{sec:SGDS}
\begin{figure}
\centerline{
\includegraphics[width=\linewidth]{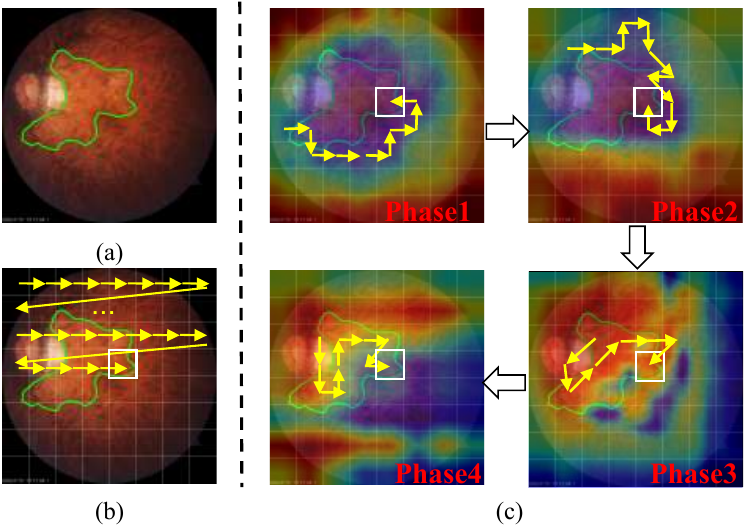}}
\caption{Visual comparison on the FundusDCA dataset between classic raster scans and our SGDS scans. Features are aggregated along yellow arrows toward the white-boxed patch, and the target DCA is highlighted in green. (a) Input images; (b) Classic raster scans; (c) Our SGDS scans capture uncertain shape contexts via a multi-phase dynamic scanning manner, progressing from the \red{reddest} patch to the \textcolor{blue}{bluest}. } 
\label{fig:intro}
\end{figure}

Existing Mamba-based models heavily rely on fixed and predefined scanning path strategies, which disrupt 2D topological continuity and degrade the interactions among distant patches. Consequently, they struggle to learn uncertain shape context and highlight the ambiguous boundaries of DCA lesions well, as shown in Fig. ~\ref{fig:intro}(b). 
To address these challenges, we develop an SGDS module to guide Mamba-based models to segment DCA lesions accurately and reliably from the perspective of multi-phase dynamic scanning, which consists of the adaptive multi-phase scan adjustment and multi-phase patch ensemble, as presented in Fig. ~\ref{fig:overview}(c).

\subsubsection{Adaptive Multi-phase Scan Adjustment}
In the SGDS module, an adaptive multi-phase scan adjustment (AMSA) method dynamically constructs long-range interactions between distant patches with the aid of spatial-semantic guidance. Specifically, the scanning process is divided into $N$ phases, each using a $1\times1$ convolution to enrich contextual diversity:
\begin{align}
    \mathsf{X}^j=\mathcal{F}^j_\text{Conv} \big(\mathsf{X}\big), 
\end{align}
where $\mathsf{X} \in \mathbb{R}^{ H^{\prime} \times W^{\prime} \times C^{\prime}}$ and $\mathsf{X}^j \in \mathbb{R}^{H^{\prime} \times W^{\prime} \times \frac{C^{\prime}}{N}}$ are the input feature maps and the corresponding generated feature maps in the $j$-th phases, respectively. ${\mathcal{F}_\text{Conv}}^j(\cdot)$ denote the corresponding 1×1 convolutional layer for the $j$-th scan phase.  
Additionally, these scan phases are cascaded so that the token sequence propagates across different scan phases, enabling the scan path to be adjusted using evolving spatial-semantic context. 
Specifically, the generated feature maps at the phase $\mathsf{Y}^{j-1}\in \mathbb{R}^{H^{\prime} \times W^{\prime} \times \frac{C^{\prime}}{N}}$ are combined with the input feature maps $\mathsf{X}^j$ at the current phase $j$, to form the phase-based feature maps $\bar{\mathsf{X}}^j \in \mathbb{R}^{H^{\prime} \times W^{\prime} \times \frac{C^{\prime}}{N}}$ as:
\begin{align}
\label{eq:xxy}
\begin{cases}
\bar{\mathsf{X}}^j= \mathsf{X}^j, &j=1, \\
\bar{\mathsf{X}}^j= \mathsf{X}^j+ \mathsf{Y}^{j-1},  &1< j\leq N. 
\end{cases}
\end{align}
The advantages of AMSA are twofold: 1) The cascading structure helps scan token sequences in multiple orders at different phases to better construct the informative interactions between distant but critical patches. 2) It provides a way for progressive refinement of spatial representations by fully leveraging evolving spatial semantics from preceding phases.
However, AMSA has limitations in emphasizing the ambiguous boundaries of DCA lesion at each phase. To tackle this issue,  we develop a Dual-Semantic-Guided Scanning (DSGS) block in the AMSA, which will be introduced in Section \ref{sec:3.3}.

\subsubsection{Multi-phase Patch Ensemble}
Although AMSA efficiently enhances interactions among distant patches, the disrupted 2D topological continuity limits any single scan path to capture complex spatial distributions of uncertain shapes. Therefore, we design a multi-phase patch ensemble via the effective utilization of the diverse feature maps $\mathsf{Y}^{j}\in \mathbb{R}^{H^{\prime} \times W^{\prime} \times \frac{C^{\prime}}{N}}$ from all $N$ scan phases, which can be written as:
\begin{align}
\mathsf{Y}= \mathcal{F}_{\text{SiLU}}\big(\mathcal{F}_{\text{Norm}}\big(\mathcal{F}_\text{Conv}([\mathsf{Y}^j]_{j=1}^N\big)\big)\big),
\end{align} 
where $\mathsf{Y}\in \mathbb{R}^{H^{\prime} \times W^{\prime} \times C^{\prime}}$ are the derived multi-view feature maps, $\mathcal{F}_\text{Conv}(\cdot)$ denotes a 1×1 convolutional layer, $ \mathcal{F}_{Norm}$ and $\mathcal{F}_{SiLU}$ are the layer normalization operator and SiLU activation function.

\subsection{Dual-Semantic-Guided Scanning Block}
\label{sec:3.3}

{As previously described, adaptive multi-phase scanning and multi-phase patch ensemble enable SGDS to capture uncertain shape contexts of DCA lesions. However, these mechanisms alone remain limited in distinguishing ambiguous lesion boundaries. To address this issue, this paper develops a novel dual-semantic-guided scanning block (DSGS) that is embedded in the adaptive multi-phase scan adjustment of SGDS module, by fully leveraging the potential of global and pixel-wise semantics with the aid of attention mechanism design in each phase, as shown in Fig.~\ref{fig:overview}(d). Therefore, DSGS with SGDS utilizes these two types of semantics to rank tokens, dynamically generate scan paths, and guide sequential interactions. This dual-semantic guidance facilitates the discrimination of ambiguous boundaries of DCA lesions while further supporting the modeling of uncertain shapes.
}

Specifically, the global semantics are applied to locate ambiguous boundaries by transforming into adaptive weights by modulating the relative significance of feature maps, which are used for enhancing global token perception. 
Formally, given $\bar{\mathsf{X}}^j \in \mathbb{R}^{H^{\prime} \times W^{\prime} \times \frac{C^{\prime}}{N}}$ as the input feature maps, global average pooling $\mathcal{F}_\text{GAP}(\cdot)$ and global maximum pooling $\mathcal{F}_\text{GMP}(\cdot)$ are first employed to extract the global semantics of features. 
Then, a shared multi-layer perceptron (MLP) $\mathcal{F}_\text{MLP}(\cdot)$ with the combination of two hidden layers and a sigmoid function $\sigma(\cdot)$ adjusts the relative channel importance $\bm{a} \in \mathbb{R}^{\frac{C^{\prime}}{N}}$.
\begin{align}
    \bm{a} = \sigma\big(\mathcal{F}_\text{MLP}(\mathcal{F}_\text{GAP}(\bar{\mathsf{X}}^j)) +
\mathcal{F}_\text{MLP}(\mathcal{F}_\text{GMP}(\bar{\mathsf{X}}^j))
\big)
\end{align}
The adaptive weights $\bm{a}$ are then attended with the original feature maps of $\hat{\mathsf{X}}^j = \bar{\mathsf{X}^j} \bigotimes \bm{a}$ to highlight informative feature maps while suppressing redundant ones. $\bigotimes$ denotes the element-wise multiplication operator with broadcasting. We then aggregate the enhanced feature maps $\hat{\mathsf{X}}$ across channels to generate the spatial-semantic-aware significance map $\bm{M}$ to further emphasize high-significance patches, 
\begin{equation}
\bm{M}=\sigma\big(\mathcal{F}_\text{Conv7$\times$7}\big( [\mathcal{F}_\text{AvgPool}\big(\hat{\mathsf{X}}^j\big); \mathcal{F}_\text{MaxPool}\big(\hat{\mathsf{X}}^j\big)]\big)\big),
\end{equation}
where $\mathcal{F}_\text{AvgPool}(\cdot)$ and $\mathcal{F}_\text{MaxPool}(\cdot)$ refer to the average pooling and maximum pooling across channels, respectively. $\mathcal{F}_\text{Conv7$\times$7}(\cdot)$ represents a convolution with the kernel size of 7$\times$7. 
The two pooling operations compress the token-wise information, and the convolution operation aggregates the surrounding features to emphasize ambiguous boundaries.

Finally, the scan sequence $\bm{s} =[s_1,\ldots,s_L] \in \mathbb{R}^{L}$ is determined with the guidance of $\bm{M}$ to prioritize the tokens with higher significance scores in the scan sequence as,
\begin{equation}
\bm{s} = \mathcal{F}_{\text{rank}}\big(\bm{M}\big),
\end{equation}
where $\mathcal{F}_\text{rank}(\cdot)$ indicates the ranking operation, which sorts the spatial indices of $\bm{M}$ in descending order according to the significance scores. Here, $L=H^{\prime} \times W^{\prime}$ is the length of the scan sequence. $\bm{s}$ contains indices mapping tokens to their original feature positions.  
By using $\bm{s}$, the 2D feature maps are converted into 1D sequences as,
\begin{equation}
\label{eqn:index}
\tilde{\mathsf{X}}^j=  \mathcal{F}_{\text{{index}}}\big({\bar{\mathsf{X}}}^j, \bm{s}\big), 
\end{equation} 
where $\tilde{{\mathsf{X}}}^j\in \mathbb{R}^{L \times     \frac{C^{\prime}}{N} }$ is the token sequences as the input to the SSM, and $\mathcal{F}_{\text{index}}(\cdot)$ refers to the function of indexing the corresponding token $\tilde{\mathsf{X}}_i^j \in \mathbb{R}^{1 \times \frac{C^{\prime}}{N} }$ on the $i$-th position of the scan sequence from the 2D feature map.

{
In the forward pass, tokens are reordered by hard sorting of their significance scores. Since the discrete sorting operation $\mathcal{F}_{\mathrm{rank}}(\cdot)$ is non-differentiable, gradients cannot be directly propagated through the reordered indices to the significance map $\bm{M}$. To address this limitation, we adopt a surrogate gradient approximation during backpropagation while retaining hard ranking operation in the forward pass. Specifically, let $G$ denote the gradient of the loss with respect to the reordered feature sequence.        
\begin{equation}
G
=
\frac{\partial\mathcal{L}}
{\partial\tilde{\mathsf{X}}^j}
\in
\mathbb{R}^{L\times\frac{C^{\prime}}{N}}.
\end{equation}
Since $\bm{s}$ records the original spatial index of each token in the ranked sequence, $\bm{s}^{-1}(i)$ denotes the ranked position of the $i$-th original token. We approximate the gradient with respect to its significance score $M_i$ by averaging the corresponding sequence gradient across channels:}
{\begin{equation}
\widehat{
\frac{\partial\mathcal{L}}
{\partial M_i}
}
=
\frac{1}{\frac{C^{\prime}}{N}}
\sum_{c=1}^{\frac{C^{\prime}}{N}}
G_{\bm{s}^{-1}(i),c},
\qquad i=1,\ldots,L.
\end{equation}}
{The channel-averaged gradient is assigned to the corresponding significance score and propagated through the DSGS. Thus, the forward pass preserves the discrete ranking $\bm{s}=\mathcal{F}_{\mathrm{rank}}(\bm{M})$, whereas the surrogate backward rule enables gradient-based optimization of $\bm{M}$ without differentiating through the ranking operation.}

{Similar to CBAM~\cite{woo2018cbam}, DSGS incorporates a channel-and-spatial attention design. However, CBAM uses attention maps to reweight feature representations, whereas DSGS ranks tokens based on significance scores derived from global and pixel-wise semantics to adaptively determine the scanning order within the SSM. The resulting sequence facilitates interactions between these two types of semantics, enhancing the discrimination of ambiguous DCA lesion boundaries.
Moreover, within the cascaded AMSA structure, scanning paths are progressively adjusted across phases according to the evolving spatial-semantic context, further supporting the modeling of uncertain shape contexts.}

Finally, the output of DSGS $\tilde{{\mathsf{X}}}^j$ is fed into Selective State-space Model $\mathcal{F}_\text{SSM}^j(\cdot)$ to extract the complex relationships among different tokens, generating its respective output token sequences $\bar{\mathsf{Y}}^j\in \mathbb{R}^{L \times \frac{C^{\prime}}{N}}$ as, 
\begin{align}
\bar{\mathsf{Y}}^j=\mathcal{F}_\text{SSM}^j\big(\tilde{\mathsf{X}}^j\big). 
\end{align}
Then the token sequences are reshaped back to the original shape of the spatial feature maps as  $\mathsf{Y}^j\in \mathbb{R}^{H^{\prime} \times W^{\prime} \times \frac{C^{\prime}}{N}}$ to propagate to the next phase.

\section{Dataset Descriptions}

To address the issue of lack of public fundus datasets for diffuse chorioretinal atrophy (DCA) in myopic maculopathy, we constructed \textbf{FundusDCA}, the first fundus-based benchmark for DCA lesion segmentation. It comprises 269 high-resolution fundus images from distinct eyes of 149 patients, collected at Wenzhou Medical University in China between November 2021 and September 2023. Participants (43 male and 106 female; age 18-60 years, mean 39.33 years) provided written informed consent, and all identifiers were anonymized. The study was approved by the Institutional Review Board (IRB) of the Eye Hospital of Wenzhou Medical University (2020-199-K-181) and registered with the Chinese Clinical Trial Registry (ChiCTR2100047424). 
Images were acquired using a Zeiss Visucam 224 retinal camera (Carl Zeiss Meditec AG, Germany) at a fixed resolution of $3,608\times3,608$ pixels.

To establish a reliable clinical annotation standard, three experienced ophthalmologists independently delineated DCA lesions, and disagreements were resolved by consensus to generate the final gold-standard annotations.
Quantitative analysis reveals substantial scale variation, with lesion areas averaging $7.66\%$ of the fundus and ranging from $0.51\%$ to $40.7\%$. As visually demonstrated in Fig.~\ref{fig:intro_viz}, FundusDCA also reflects considerable geometric diversity and ambiguous boundaries.
{For standardized evaluation, we partitioned the FundusDCA at the patient level into training, validation, and testing subsets, comprising $183$, $43$, and $43$ fundus images from $101$, $24$, and $24$ patients, respectively. No patient was shared across subsets, and bilateral images from the same patient were assigned to the same subset. No duplicate or follow-up images were included.}

Moreover, we further evaluate the effectiveness and generalization ability of SBA-Mamba on two widely used lesion segmentation benchmarks: PALM~\cite{fu_2019_PALM} and ISIC-2016\&PH$^2$~\cite{gutman2016skin}.

\textbf{PALM}~\cite{fu_2019_PALM} for patchy retinal atrophy segmentation. The dataset consists of $1,200$ color fundus images from $720$ subjects. Among them, $870$ samples contain manually annotated lesions. Image resolutions are either $2,124\times2,056$ or $1,444\times1,444$ pixels. Since official validation and test annotations are not publicly available, $311$ annotated images were randomly split into $185$, $63$, and $63$ samples for training, validation, and testing, respectively.

\textbf{ISIC-2016\&PH$^2$} for skin lesion segmentation. This benchmark combines $1,279$ dermoscopy images from ISIC-2016~\cite{gutman2016skin} and $200$ images from PH$^2$~\cite{mendoncca_2013_ph2Dataset}.
Following standard practice~\cite{wang2023xbound,Xu_2024_SkinFormer}, $900$ official training samples from ISIC-2016 were used for training, $379$ test images from ISIC-2016 were used for validation, and the PH$^2$ dataset was used exclusively for testing. Lesion sizes range from $0.27\%$ to $99.54\%$ of the image area, with an average of $27.41\%$.

\section{Experimental Results}
\subsection{Experimental Settings}
\subsubsection{Compared Methods}
The proposed SBA-Mamba is compared with {twenty} state-of-the-art deep segmentation networks, which are grouped into {four} categories as follows:

\noindent \textbf{FCN-based networks:} U-Net~\cite{ronneberger2015unet}, UNeXt~\cite{valanarasu2022unext}, and UNet++~\cite{zhou2018unet++}.

\noindent \textbf{Transformer-based networks:} MedT~\cite{valanarasu2021medT}, TransUNet~\cite{chen2024transunet}, Swin-Unet~\cite{Cao_2023_swinunet}, EfficientViT~\cite{cai2023efficientvit}, and XBound-Former~\cite{wang2023xbound}.

\noindent {\textbf{SAM-based models:}  SAM~\cite{SAM}, MedSAM~\cite{ma2024medSAM}, and SAM2~\cite{ICLR2025_SAM2}. All three models are fine-tuned using low-rank adaptation (LoRA) with a rank of 8. To ensure the fair comparison, no prompts are provided during training or inference.}

\noindent \textbf{Mamba-based models:} VM-UNet~\cite{ruan2024vm}, GrootVL~\cite{xiao2024grootvl}, CCViM~\cite{Zhu_2025TMI_CCViM},
EfficientViM~\cite{Lee_2025_EfficientViM}, MambaVision~\cite{Hatamizadeh_2025_MambaVision}, GroupMamba~\cite{shaker2025groupmamba}, Samba~\cite{He_2025_Samba}, DefMamba~\cite{Liu_2025_DefMamba}, and {Switch-UMamba~\cite{zhang2026switch}}. 

\subsubsection{Evaluation Metrics}
In this paper, we evaluate the general performance of all deep segmentation networks from {four} views quantitatively: segmentation metrics, trustworthiness, {statistical significance,} and model complexity.

\noindent \textbf{Segmentation:} Metrics that quantify the agreement between ground-truth and predicted lesion segmentation results, including Intersection over Union (IoU), DICE Similarity Coefficient (DSC), and the 95th percentile Hausdorff Distance (HD95).

\noindent \textbf{Trustworthiness metrics:} Metrics that assess the trustworthiness of model predictions, including the Brier Score (BS) and Expected Calibration Error (ECE).

\noindent {\textbf{Statistical significance metrics:} Metrics that assess whether statistically significant differences exist between our method and competitive methods, including $p$-values from two-sided Welch's $t$-tests on IoU and 95\% confidence intervals (CI) for each method's mean IoU. The CI column reports the interval half-width across five runs.}

\noindent \textbf{Model complexity:} Metrics that reflect model size and computational cost, including the number of parameters (Params.) and giga floating-point operations (GFLOPs).

\subsubsection{Implementation Details}
All experiments are conducted on a workstation equipped with an NVIDIA RTX A6000 GPU with 48 GB memory. The Adam optimizer is used with a momentum of 0.9 and a weight decay of 0.0001. The learning rate is initialized to 0.0005 and dynamically adjusted using a cosine annealing scheduler. The model is trained for 400 epochs with a batch size of 16. Early stop will be executed if no significant gains are observed for 10 consecutive epochs. 
{Following common experimental settings in medical image segmentation studies~\cite{wang2023xbound,wu2020automated,Zhu_2025TMI_CCViM}, input images are resized to $256\times256$ pixels to balance segmentation metrics and computational cost. We additionally evaluate $512\times512$ inputs in the input-resolution sensitivity analysis. All comparative experiments are repeated five times, and the results are reported as mean $\pm$ standard deviation. Statistical significance is assessed by comparing SBA-Mamba with each competitive method on IoU using two-sided Welch's $t$-tests.}
Results of all the compared models are obtained under the same experimental settings to ensure a fair comparison. The code is available at https://github.com/hermition/SBA-Mamba.

\begin{table*}[!t]
\renewcommand{\arraystretch}{1.15}
\centering
\caption{Performance comparison on the FundusDCA dataset. {Results are reported as mean $\pm$ sample standard deviation over five runs. The $p$-values compare each method with SBA-Mamba on IoU using two-sided Welch's $t$-tests.} SBA-Mamba achieves the best segmentation metrics and trustworthiness metrics. Best results are \textbf{bold}. The second-best results are \underline{underlined}.}
\resizebox{\textwidth}{!}{\begin{tabular}{clrrrrrrcrr}
\toprule
& \multirow{2}{*}{Method} & \multicolumn{3}{c}{Segmentation Accuracy} & \multicolumn{2}{c}{Trustworthiness} & \multicolumn{2}{c}{{Statistical}} & \multicolumn{2}{c}{Complexity} \\
\cmidrule(r){3-5} \cmidrule{6-7} \cmidrule(l){8-9} \cmidrule(l){10-11}
& & IoU$\uparrow$ & DICE$\uparrow$ & HD95$\downarrow$ & \makecell[c]{BS$\downarrow$} & ECE$\downarrow$ & {$p$-value} & {\makecell{Significance\\95\% CI}} & Params.$\downarrow$ & GFLOPs$\downarrow$ \\
\midrule

\multirow{3}{*}{\rotatebox{90}{FCNs}}
& U-Net $_{\text{(MICCAI'15, \cite{ronneberger2015unet})}}$ & {$0.646 \pm 0.0054$} & {$0.779 \pm 0.0038$} & {$6.480 \pm 0.2900$} & {$0.032 \pm 0.0007$} & {$0.028 \pm 0.0007$} & {$<0.05$} & {$0.0067$} & 31.038 & 54.737 \\
& UNet++ $_{\text{(MICCAIW'18, \cite{zhou2018unet++})}}$ & {$0.657 \pm 0.0027$} & {$0.788 \pm 0.0025$} & {$6.020 \pm 0.3100$} & {$0.032 \pm 0.0007$} & {$0.028 \pm 0.0006$} & {$<0.05$} & {$0.0034$} & 26.079 & 18.449 \\
& UNeXt $_{\text{(MICCAI'22, \cite{valanarasu2022unext})}}$ & {$0.673 \pm 0.0052$} & {$0.801 \pm 0.0043$} & {$5.490 \pm 0.1800$} & {$0.029 \pm 0.0006$} & {$\underline{0.025 \pm 0.0006}$} & {$<0.05$} & {$0.0065$} & 1.472 & 0.573 \\

\midrule
\multirow{5}{*}{\rotatebox{90}{Transformers}}
& MedT $_{\text{(MICCAI'21, \cite{valanarasu2021medT})}}$ & {$0.653 \pm 0.0132$} & {$0.788 \pm 0.0102$} & {$5.800 \pm 0.6300$} & {$0.032 \pm 0.0011$} & {$0.028 \pm 0.0008$} & {$<0.05$} & {$0.0164$} & 1.371 & 2.406 \\
& Swin-Unet $_{\text{(ECCVW'23, \cite{Cao_2023_swinunet})}}$ & {$0.618 \pm 0.0225$} & {$0.761 \pm 0.0168$} & {$7.964 \pm 2.0200$} & {$0.036 \pm 0.0010$} & {$0.032 \pm 0.0012$} & {$<0.05$} & {$0.0279$} & 41.341 & 11.359 \\
& EfficientViT $_{\text{(ICCV'23, \cite{cai2023efficientvit})}}$ & {$0.660 \pm 0.0070$} & {$0.791 \pm 0.0054$} & {$5.520 \pm 0.3500$} & {$0.031 \pm 0.0014$} & {$0.027 \pm 0.0022$} & {$<0.05$} & {$0.0087$} & 41.047 & 13.031 \\
& XBound-Former $_{\text{(TMI'23, \cite{wang2023xbound})}}$ & {$0.671 \pm 0.0052$} & {$0.799 \pm 0.0039$} & {$\underline{4.796 \pm 0.1749}$} & {$\underline{0.028 \pm 0.0008}$} & {$0.035 \pm 0.0008$} & {$<0.05$} & {$0.0065$} & 29.631 & 6.538 \\
& TransUNet $_{\text{(MedIA'24, \cite{chen2024transunet})}}$ & {$0.662 \pm 0.0011$} & {$0.794 \pm 0.0009$} & {$6.641 \pm 0.7135$} & {$0.031 \pm 0.0004$} & {$0.026 \pm 0.0009$} & {$<0.05$} & {$0.0014$} & 93.231 & 32.228 \\

\midrule
\multirow{5}{*}{\rotatebox{90}{~~~~~~{SAMs}}}
& {SAM $_{\text{(ICCV’23, \cite{SAM})}}$} & {$0.670 \pm 0.0029$} & {$0.798 \pm 0.0022$} & {$6.163 \pm 0.1919$} & {$0.030 \pm 0.0002$} & {$0.027 \pm 0.0002$} & {$<0.05$} & {$0.0036$} & {94.030} & {373.350} \\
& {MedSAM $_{\text{(NC’24, \cite{ma2024medSAM})}}$}  & {$0.673 \pm 0.0090$} & {$0.800 \pm 0.0064$} & {$5.948 \pm 0.5841$} & {$0.030 \pm 0.0007$} & {$\underline{0.025 \pm 0.0008}$} & {$<0.05$} & {$0.0112$} & {94.030}&  {373.350} \\
& {SAM2  $_{\text{(ICLR’25, \cite{ICLR2025_SAM2})}}$} & {$0.676 \pm 0.0052$} & {$\underline{0.803 \pm 0.0038}$} & {$5.237 \pm 0.3837$} & {$0.030 \pm 0.0005$} & {$0.027 \pm 0.0008$} & {$<0.05$} & {$0.0065$} & {81.165} &  {270.560} \\

\midrule
\multirow{9}{*}{\rotatebox{90}{Mambas}}
& VM-UNet $_{\text{(ACM TOMM'25, \cite{ruan2024vm})}}$ & {$0.648 \pm 0.0146$} & {$0.782 \pm 0.0096$} & {$6.762 \pm 0.3098$} & {$0.033 \pm 0.0005$} & {$0.028 \pm 0.0005$} & {$<0.05$} & {$0.0181$} & 34.622 & 7.562 \\
& GrootVL $_{\text{(NeurIPS'24, \cite{xiao2024grootvl})}}$ & {$0.610 \pm 0.0409$} & {$0.754 \pm 0.0305$} & {$8.974 \pm 1.8705$} & {$0.036 \pm 0.0046$} & {$0.028 \pm 0.0027$} & {$<0.05$} & {$0.0508$} & 19.032 & 11.784 \\
& CCViM $_{\text{(TMI'25, \cite{Zhu_2025TMI_CCViM})}}$ & {$0.652 \pm 0.0079$} & {$0.783 \pm 0.0053$} & {$6.427 \pm 0.1566$} & {$0.033 \pm 0.0002$} & {$0.030 \pm 0.0005$} & {$<0.05$} & {$0.0098$} & 23.613 & 4.566 \\
& EfficientViM $_{\text{(CVPR'25, \cite{Lee_2025_EfficientViM})}}$ & {$0.643 \pm 0.0034$} & {$0.777 \pm 0.0018$} & {$6.831 \pm 0.2192$} & {$0.033 \pm 0.0006$} & {$0.027 \pm 0.0025$} & {$<0.05$} & {$0.0042$} & 21.677 & 1.431 \\
& MambaVision $_{\text{(CVPR'25, \cite{Hatamizadeh_2025_MambaVision})}}$ & {$0.674 \pm 0.0064$} & {$0.800 \pm 0.0051$} & {$5.331 \pm 0.2344$} & {$0.031 \pm 0.0004$} & {$0.026 \pm 0.0015$} & {$<0.05$} & {$0.0079$} & 36.768 & 18.583 \\
& GroupMamba $_{\text{(CVPR'25, \cite{shaker2025groupmamba})}}$ & {$0.653 \pm 0.0137$} & {$0.786 \pm 0.0101$} & {$6.845 \pm 0.4885$} & {$0.033 \pm 0.0002$} & {$0.029 \pm 0.0011$} & {$<0.05$} & {$0.0170$} & 57.594 & 23.749 \\
& Samba $_{\text{(CVPR'25, \cite{He_2025_Samba})}}$ & {$0.641 \pm 0.0160$} & {$0.776 \pm 0.0116$} & {$7.865 \pm 0.5109$} & {$0.033 \pm 0.0016$} & {$0.028 \pm 0.0020$} & {$<0.05$} & {$0.0199$} & 49.595 & 15.244 \\
& DefMamba $_{\text{(CVPR'25, \cite{Liu_2025_DefMamba})}}$ & {$0.677 \pm 0.0191$} & {$\underline{0.803 \pm 0.0132}$} & {$5.163 \pm 0.7783$} & {$0.030 \pm 0.0021$} & {$0.026 \pm 0.0019$} & {$<0.05$} & {$0.0237$} & 64.175 & 10.917 \\
& {Switch-UMamba $_{\text{(MedIA'26, \cite{zhang2026switch})}}$} & {$\underline{0.680 \pm 0.0069}$} & {$0.802 \pm 0.0052$} & {$9.049 \pm 1.5012$} & {$0.029 \pm 0.0005$} & {$\underline{0.025 \pm 0.0006}$} & {$<0.05$} & {$0.0086$} & 40.333 & 14.960 \\
\rowcolor{gray!20} \cellcolor{white} & \textbf{SBA-Mamba (Ours)} & {$\mathbf{0.705 \pm 0.0021}$} & {$\mathbf{0.822 \pm 0.0011}$} & {$\mathbf{4.359 \pm 0.2595}$} & {$\mathbf{0.026 \pm 0.0003}$} & {$\mathbf{0.023 \pm 0.0002}$} & {---} & {$0.0026$} & 21.488 & 10.551 \\

\bottomrule
\end{tabular}
}
\label{tab:compare_dca}
\end{table*}

\begin{table*}[!t]
\renewcommand{\arraystretch}{1.15}
\centering

\caption{{Performance comparison on the FundusDCA dataset at $512\times512$ input resolution. Results are reported as mean $\pm$ sample standard deviation over five runs. The $p$-values compare each method with SBA-Mamba on IoU using two-sided Welch's $t$-tests. SBA-Mamba achieves the best segmentation metrics and trustworthiness metrics. Best results are \textbf{bold}. The second-best results are \underline{underlined}.}}
\resizebox{\textwidth}{!}{\begin{tabular}{clrrrrrccr}
\toprule
& \multirow{2}{*}{Method} & \multicolumn{3}{c}{Segmentation Accuracy} & \multicolumn{2}{c}{Trustworthiness} & \multicolumn{2}{c}{{Statistical}} & \multicolumn{1}{c}{Complexity} \\
\cmidrule(r){3-5} \cmidrule{6-7} \cmidrule(l){8-9} \cmidrule(lr){10-10}
& & IoU$\uparrow$ & DICE$\uparrow$ & HD95$\downarrow$ & \makecell[c]{BS$\downarrow$} & ECE$\downarrow$ & {$p$-value} & {\makecell{Significance\\95\% CI}} & GFLOPs$\downarrow$ \\
\midrule

\multirow{3}{*}{\rotatebox{90}{FCNs}}
& U-Net $_{\text{(MICCAI'15, \cite{ronneberger2015unet})}}$ & {$0.650 \pm 0.0047$} & {$0.781 \pm 0.0049$} & {$17.450 \pm 9.0200$} & {$0.032 \pm 0.0002$} & {$0.028 \pm 0.0007$} & {$<0.05$} & {$0.0058$} & {218.951} \\
& UNet++ $_{\text{(MICCAIW'18, \cite{zhou2018unet++})}}$ & {$0.672 \pm 0.0111$} & {$0.800 \pm 0.0085$} & {$12.079 \pm 1.3140$} & {$0.032 \pm 0.0017$} & {$0.029 \pm 0.0015$} & {$<0.05$} & {$0.0137$} & {73.799} \\
& UNeXt $_{\text{(MICCAI'22, \cite{valanarasu2022unext})}}$ & {$0.662 \pm 0.0083$} & {$0.792 \pm 0.0066$} & {$10.800 \pm 0.6600$} & {$0.032 \pm 0.0022$} & {$0.030 \pm 0.0025$} & {$<0.05$} & {$0.0103$} & {2.292} \\

\midrule
\multirow{5}{*}{\rotatebox{90}{Transformers}}
& MedT $_{\text{(MICCAI'21, \cite{valanarasu2021medT})}}$ & {$0.664 \pm 0.0272$} & {$0.796 \pm 0.0191$} & {$10.330 \pm 1.8800$} & {$0.031 \pm 0.0021$} & {$0.027 \pm 0.0006$} & {$<0.05$} & {$0.0338$} & {10.613} \\
& Swin-Unet $_{\text{(ECCVW'23, \cite{Cao_2023_swinunet})}}$ & {$0.629 \pm 0.0037$} & {$0.767 \pm 0.0027$} & {$12.000 \pm 0.0400$} & {$0.035 \pm 0.0007$} & {$0.032 \pm 0.0010$} & {$<0.05$} & {$0.0046$} & {45.436} \\
& EfficientViT $_{\text{(ICCV'23, \cite{cai2023efficientvit})}}$ & {$0.642 \pm 0.0119$} & {$0.777 \pm 0.0100$} & {$14.854 \pm 3.0333$} & {$0.033 \pm 0.0018$} & {$0.029 \pm 0.0021$} & {$<0.05$} & {$0.0148$} & {52.121} \\
& XBound-Former $_{\text{(TMI'23, \cite{wang2023xbound})}}$ & {$0.676 \pm 0.0077$} & {$0.803 \pm 0.0056$} & {$8.477 \pm 0.1727$} & {$\underline{0.029 \pm 0.0018}$} & {$0.032 \pm 0.0018$} & {$<0.05$} & {$0.0096$} & {26.142} \\
& TransUNet $_{\text{(MedIA'24, \cite{chen2024transunet})}}$ & {$0.676 \pm 0.0113$} & {$0.802 \pm 0.0109$} & {$15.160 \pm 10.1300$} & {$0.030 \pm 0.0011$} & {$0.028 \pm 0.0013$} & {$<0.05$} & {$0.0140$} & {129.255} \\

\midrule
\multirow{3}{*}{\rotatebox{90}{~~~~~~{SAMs}}}
& {SAM $_{\text{(ICCV’23, \cite{SAM})}}$} & {$0.672 \pm 0.0093$} & {$0.797 \pm 0.0082$} & {$10.034 \pm 0.9663$} & {$0.030 \pm 0.0012$} & {$0.028 \pm 0.0014$} & {$<0.05$} & {$0.0115$} & {373.349} \\
& {MedSAM $_{\text{(NC’24, \cite{ma2024medSAM})}}$}  & {$0.675 \pm 0.0018$} & {$0.803 \pm 0.0011$} & {$8.735 \pm 0.6405$} & {$0.031 \pm 0.0003$} & {$0.028 \pm 0.0006$} & {$<0.05$} & {$0.0023$} & {373.349} \\
& {SAM2  $_{\text{(ICLR’25, \cite{ICLR2025_SAM2})}}$} & {$0.677 \pm 0.0056$} & {$0.801 \pm 0.0051$} & {$\underline{8.408 \pm 0.5633}$} & {$0.030 \pm 0.0004$} & {$0.027 \pm 0.0004$} & {$<0.05$} & {$0.0070$} & {270.561} \\

\midrule
\multirow{9}{*}{\rotatebox{90}{Mambas}}
& VM-UNet $_{\text{(ACM TOMM'25, \cite{ruan2024vm})}}$ & {$0.596 \pm 0.0129$} & {$0.740 \pm 0.0116$} & {$18.760 \pm 1.5000$} & {$0.038 \pm 0.0019$} & {$0.032 \pm 0.0019$} & {$<0.05$} & {$0.0160$} & {30.249} \\
& GrootVL $_{\text{(NeurIPS'24, \cite{xiao2024grootvl})}}$ & {$0.647 \pm 0.0126$} & {$0.779 \pm 0.0120$} & {$18.990 \pm 6.9900$} & {$0.031 \pm 0.0006$} & {$0.028 \pm 0.0010$} & {$<0.05$} & {$0.0156$} & {47.134} \\
& CCViM $_{\text{(TMI'25, \cite{Zhu_2025TMI_CCViM})}}$ & {$0.641 \pm 0.0193$} & {$0.777 \pm 0.0147$} & {$13.400 \pm 1.4400$} & {$0.033 \pm 0.0020$} & {$0.028 \pm 0.0016$} & {$<0.05$} & {$0.0240$} & {18.264} \\
& EfficientViM $_{\text{(CVPR'25, \cite{Lee_2025_EfficientViM})}}$ & {$0.645 \pm 0.0038$} & {$0.777 \pm 0.0029$} & {$22.496 \pm 0.5497$} & {$0.033 \pm 0.0004$} & {$\underline{0.025 \pm 0.0012}$} & {$<0.05$} & {$0.0047$} & {5.436} \\
& MambaVision $_{\text{(CVPR'25, \cite{Hatamizadeh_2025_MambaVision})}}$ & {$0.672 \pm 0.0066$} & {$0.800 \pm 0.0047$} & {$10.270 \pm 0.9800$} & {$\underline{0.029 \pm 0.0010}$} & {$\underline{0.025 \pm 0.0015}$} & {$<0.05$} & {$0.0082$} & {53.607} \\

& GroupMamba $_{\text{(CVPR'25, \cite{shaker2025groupmamba})}}$ & {$0.673 \pm 0.0117$} & {$0.800 \pm 0.0082$} & {$11.470 \pm 1.4700$} & {$0.030 \pm 0.0013$} & {$0.027 \pm 0.0014$} & {$<0.05$} & {$0.0145$} & {94.993} \\

& Samba $_{\text{(CVPR'25, \cite{He_2025_Samba})}}$ & {$0.661 \pm 0.0020$} & {$0.793 \pm 0.0015$} & {$11.400 \pm 1.4500$} & {$0.031 \pm 0.0008$} & {$\underline{0.025 \pm 0.0002}$} & {$<0.05$} & {$0.0025$} & {60.976} \\

& DefMamba $_{\text{(CVPR'25, \cite{Liu_2025_DefMamba})}}$ & {$\underline{0.680 \pm 0.0036}$} & {$\underline{0.806 \pm 0.0025}$} & {$9.460 \pm 0.4800$} & {$\underline{0.029 \pm 0.0008}$} & {$\underline{0.025 \pm 0.0007}$} & {$<0.05$} & {$0.0045$} & {43.640} \\

& {Switch-UMamba  $_{\text{(MedIA'26, \cite{zhang2026switch})}}$} & {$0.677 \pm 0.0047$} & {$0.805 \pm 0.0014$} & {$8.720 \pm 0.6000$} & {$\underline{0.029 \pm 0.0001}$} & {$\underline{0.025 \pm 0.0008}$} & {$<0.05$} & {$0.0058$} & {161.508} \\

\rowcolor{gray!20} \cellcolor{white}
& \textbf{SBA-Mamba (Ours)} & {$\mathbf{0.704 \pm 0.0031}$} & {$\mathbf{0.822 \pm 0.0015}$} & {$\mathbf{8.112 \pm 0.0863}$} & {$\mathbf{0.028 \pm 0.0005}$} & {$\mathbf{0.024 \pm 0.0005}$} & {---} & {$0.0038$} & {42.199} \\

\bottomrule
\end{tabular}
}
\label{tab:compare_dca_512}
\end{table*}

\subsection{Comparison with State-of-the-Art Models} 

We first evaluate the proposed SBA-Mamba against twenty state-of-the-art (SOTA) models on the FundusDCA dataset. The quantitative results are summarized in Table~\ref{tab:compare_dca}. 
{We additionally conduct experiments on the FundusDCA dataset at an input resolution of $512\times512$ to analyze input-resolution sensitivity, as shown in Table~\ref{tab:compare_dca_512}.}
To thoroughly assess the generalization capability of our model, we subsequently conduct cross-task validation on two additional benchmarks, \ie, ISIC-2016\&PH$^2$ and PALM. These results are presented in Tables~\ref{tab:isic} and~\ref{tab:palm}. 
Notably, while the second-best methods vary across datasets, SBA-Mamba consistently establishes the new SOTA in both segmentation metrics and trustworthiness metrics on all three datasets while maintaining competitive model complexities.

\subsubsection{Results on FundusDCA Dataset}

\begin{figure}
\centerline{
\includegraphics[width=\linewidth]{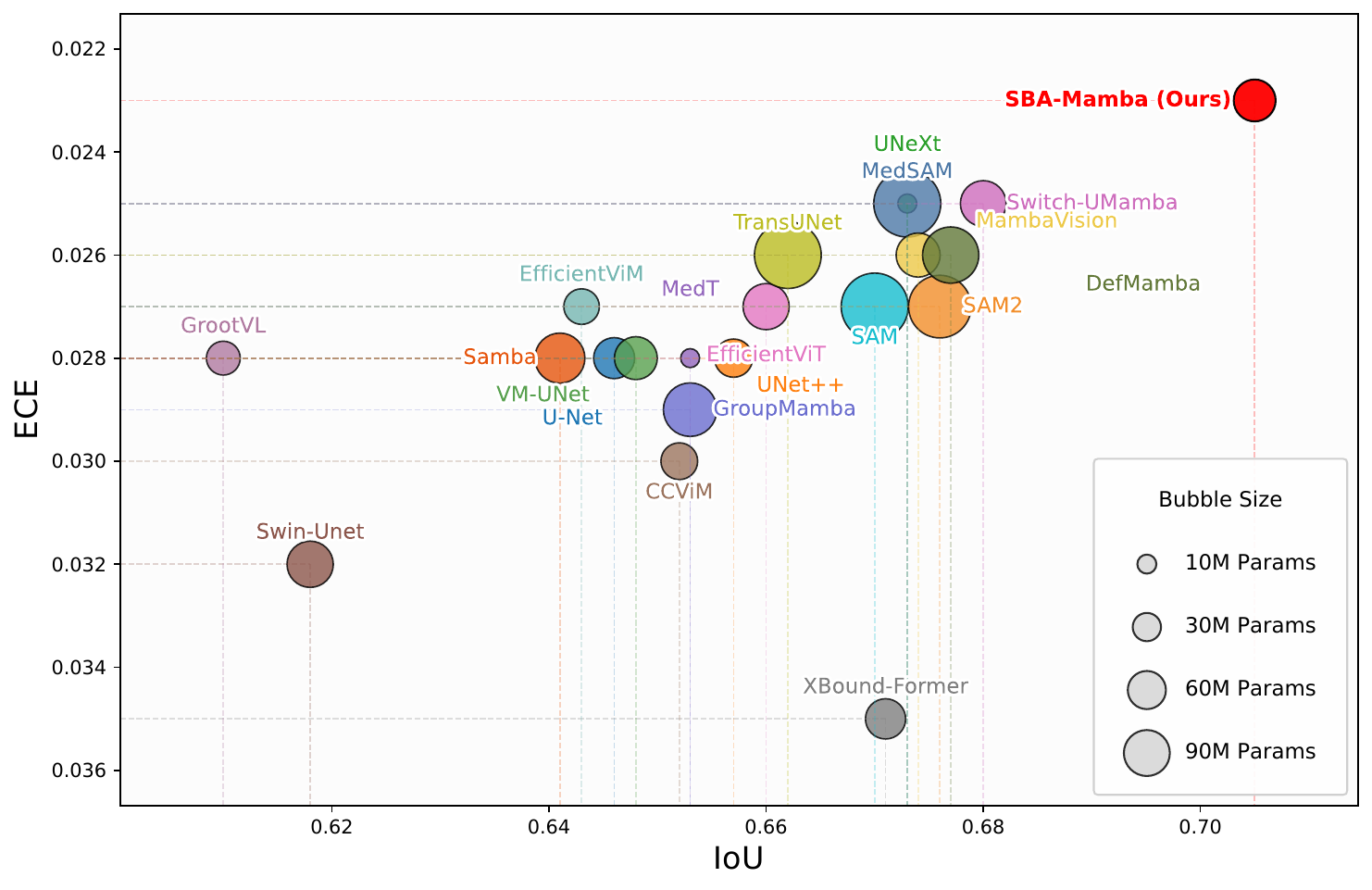}}
\caption{Comparison with twenty SOTA methods on the FundusDCA dataset. The scatter plot shows the trade-offs among segmentation (IoU $\uparrow$), trustworthiness (ECE $\downarrow$), and model complexity (Params. $\downarrow$) metrics. Bubble size is proportional to the number of parameters; larger bubbles indicate more complex models.}
\label{fig:params_scatter}
\end{figure}

As shown in Table~\ref{tab:compare_dca}, SBA-Mamba outperforms all compared methods in segmentation accuracy and trustworthiness, {with statistically significant improvements in IoU at $p<0.05$.
Compared with the second-best-performing method, Switch-UMamba~\cite{zhang2026switch}, SBA-Mamba improves IoU and DICE by 2.5 and 2.0 percentage points, respectively. It also reduces HD95 by 4.690, BS by 0.003, and ECE by 0.002.
Among the evaluated segmentation foundation models, SAM2~\cite{ICLR2025_SAM2} achieves the highest IoU and DICE. SBA-Mamba further outperforms SAM2 by 2.9 and 1.9 percentage points in these metrics, while reducing HD95 from 5.237 to 4.359.}
These results highlight the effectiveness of SGDS and DSGS in modeling uncertain lesion shapes and ambiguous boundaries.
\\ \\
Fig.~\ref{fig:params_scatter} illustrates the trade-offs among segmentation metrics, trustworthiness, and model complexity. 
{SBA-Mamba achieves the highest IoU and lowest ECE with only 21.488M parameters and 10.551 GFLOPs. 
This corresponds to 53.3\% of the parameters and 70.5\% of the GFLOPs of Switch-UMamba, and 26.5\% and 3.9\% of those of SAM2, respectively.}

\begin{table*}[!t]
\centering
\setlength{\tabcolsep}{5.8pt} \caption{Performance Comparisons on PALM. Results are reported as mean $\pm$ sample standard deviation over five runs. {The $p$-values compare each method with SBA-Mamba on IoU using two-sided Welch's $t$-tests.} SBA-Mamba achieves the best segmentation metrics and trustworthiness metrics. Best results are \textbf{bold}. The second-best results are \underline{underlined}.}
\resizebox{\textwidth}{!}{\begin{tabular}{clccccccc}
\toprule
& \multirow{2}{*}{Method} & \multicolumn{3}{c}{Segmentation Accuracy} & \multicolumn{2}{c}{Trustworthiness} & \multicolumn{2}{c}{{Statistical}} \\
\cmidrule(r){3-5} \cmidrule{6-7} \cmidrule(l){8-9}
& & IoU$\uparrow$ & DICE$\uparrow$ & HD95$\downarrow$ & BS$\downarrow$ & ECE$\downarrow$ & {$p$-value} & {\makecell{Significance\\95\% CI}} \\
\midrule
\multirow{3}{*}{\rotatebox{90}{FCNs}}
& U-Net $_{\text{(MICCAI'15, \cite{ronneberger2015unet})}}$ & {$0.586 \pm 0.0089$} & {$0.721 \pm 0.0089$} & {$18.570 \pm 1.7400$} & {$0.044 \pm 0.0024$} & {$0.040 \pm 0.0025$} & {$<0.05$} & {$0.0111$} \\
& UNet++ $_{\text{(MICCAIW'18, \cite{zhou2018unet++})}}$ & {$0.658 \pm 0.0123$} & {$0.778 \pm 0.0107$} & {$16.340 \pm 2.6900$} & {$0.035 \pm 0.0015$} & {$0.031 \pm 0.0015$} & {$<0.05$} & {$0.0153$} \\
& UNeXt $_{\text{(MICCAI'22, \cite{valanarasu2022unext})}}$ & {$0.647 \pm 0.0091$} & {$0.771 \pm 0.0063$} & {$13.370 \pm 2.9800$} & {$0.035 \pm 0.0013$} & {$0.032 \pm 0.0017$} & {$<0.05$} & {$0.0113$} \\

\midrule
\multirow{5}{*}{\rotatebox{90}{Transformers}}
& MedT $_{\text{(MICCAI'21, \cite{valanarasu2021medT})}}$ & {$0.580 \pm 0.0081$} & {$0.720 \pm 0.0076$} & {$22.480 \pm 0.4800$} & {$0.042 \pm 0.0017$} & {$0.036 \pm 0.0024$} & {$<0.05$} & {$0.0101$} \\
& Swin-Unet $_{\text{(ECCVW'23, \cite{Cao_2023_swinunet})}}$ & {$0.516 \pm 0.0074$} & {$0.668 \pm 0.0062$} & {$26.040 \pm 1.4000$} & {$0.052 \pm 0.0013$} & {$0.045 \pm 0.0017$} & {$<0.05$} & {$0.0092$} \\
& EfficientViT $_{\text{(ICCV'23, \cite{cai2023efficientvit})}}$ & {$0.642 \pm 0.0087$} & {$0.764 \pm 0.0100$} & {$21.150 \pm 3.6878$} & {$0.036 \pm 0.0026$} & {$0.033 \pm 0.0025$} & {$<0.05$} & {$0.0108$} \\
& XBound-Former $_{\text{(TMI'23, \cite{wang2023xbound})}}$ & {$0.634 \pm 0.0357$} & {$0.765 \pm 0.0278$} & {$14.264 \pm 2.1955$} & {$0.036 \pm 0.0030$} & {$0.044 \pm 0.0042$} & {$<0.05$} & {$0.0443$} \\
& TransUNet $_{\text{(MedIA'24, \cite{chen2024transunet})}}$ & {$0.627 \pm 0.0090$} & {$0.754 \pm 0.0088$} & {$19.360 \pm 2.1000$} & {$0.041 \pm 0.0011$} & {$0.037 \pm 0.0008$} & {$<0.05$} & {$0.0112$} \\

\midrule
\multirow{3}{*}{\rotatebox{90}{~~~~~~{SAMs}}}
& {SAM $_{\text{(ICCV’23, \cite{SAM})}}$} & {$0.579 \pm 0.0074$} & {$0.723 \pm 0.0063$} & {$13.896 \pm 1.1135$} & {$0.042 \pm 0.0017$} & {$0.033 \pm 0.0011$} & {$<0.05$} & {$0.0092$} \\
& {MedSAM $_{\text{(NC’24, \cite{ma2024medSAM})}}$}  & {$0.627 \pm 0.0190$} & {$0.765 \pm 0.0148$} & {$11.535 \pm 0.9885$} & {$0.037 \pm 0.0017$} & {$0.031 \pm 0.0018$} & {$<0.05$} & {$0.0236$} \\
& {SAM2  $_{\text{(ICLR’25, \cite{ICLR2025_SAM2})}}$} & {$0.625 \pm 0.0358$} & {$0.764 \pm 0.0274$} & {$\underline{11.287 \pm 1.7149}$} & {$0.036 \pm 0.0044$} & {$\underline{0.030 \pm 0.0053}$} & {$<0.05$} & {$0.0445$} \\

\midrule
\multirow{9}{*}{\rotatebox{90}{Mambas}}
& GrootVL $_{\text{(NeurIPS'24, \cite{xiao2024grootvl})}}$ & {$0.577 \pm 0.0072$} & {$0.719 \pm 0.0057$} & {$23.930 \pm 1.7200$} & {$0.042 \pm 0.0011$} & {$0.035 \pm 0.0015$} & {$<0.05$} & {$0.0089$} \\
& VM-UNet $_{\text{(ACM TOMM'25, \cite{ruan2024vm})}}$ & {$0.578 \pm 0.0091$} & {$0.718 \pm 0.0073$} & {$15.610 \pm 2.9300$} & {$0.044 \pm 0.0026$} & {$0.037 \pm 0.0026$} & {$<0.05$} & {$0.0113$} \\
& CCViM $_{\text{(TMI'25, \cite{Zhu_2025TMI_CCViM})}}$ & {$0.603 \pm 0.0060$} & {$0.735 \pm 0.0064$} & {$14.440 \pm 2.1900$} & {$0.043 \pm 0.0025$} & {$0.038 \pm 0.0030$} & {$<0.05$} & {$0.0074$} \\
& EfficientViM $_{\text{(CVPR'25, \cite{Lee_2025_EfficientViM})}}$ & {$0.506 \pm 0.0189$} & {$0.658 \pm 0.0159$} & {$18.419 \pm 1.3575$} & {$0.050 \pm 0.0007$} & {$0.038 \pm 0.0006$} & {$<0.05$} & {$0.0235$} \\
& MambaVision $_{\text{(CVPR'25, \cite{Hatamizadeh_2025_MambaVision})}}$ & {$0.638 \pm 0.0143$} & {$0.767 \pm 0.0112$} & {$14.140 \pm 3.9600$} & {$0.037 \pm 0.0016$} & {$0.033 \pm 0.0022$} & {$<0.05$} & {$0.0178$} \\
& GroupMamba $_{\text{(CVPR'25, \cite{shaker2025groupmamba})}}$ & {$\underline{0.669 \pm 0.0084}$} & {$\underline{0.784 \pm 0.0084}$} & {$14.960 \pm 1.2700$} & {$\underline{0.034 \pm 0.0017}$} & {\underline{$0.030 \pm 0.0014$}} & {$<0.05$} & {$0.0104$} \\
& Samba $_{\text{(CVPR'25, \cite{He_2025_Samba})}}$ & {$0.622 \pm 0.0165$} & {$0.754 \pm 0.0161$} & {$16.350 \pm 2.4100$} & {$0.039 \pm 0.0026$} & {$0.033 \pm 0.0031$} & {$<0.05$} & {$0.0205$} \\
& DefMamba $_{\text{(CVPR'25, \cite{Liu_2025_DefMamba})}}$ & {$0.654 \pm 0.0165$} & {$0.775 \pm 0.0167$} & {$15.570 \pm 4.1400$} & {$0.036 \pm 0.0027$} & {$0.031 \pm 0.0026$} & {$<0.05$} & {$0.0205$} \\
& {Switch-UMamba $_{\text{(MedIA'26, \cite{zhang2026switch})}}$}  & {$0.660 \pm 0.0050$} & {$0.763 \pm 0.0047$} & {$15.430 \pm 0.4400$} & {$\underline{0.034 \pm 0.0019}$} & {$0.031 \pm 0.0018$} & {$<0.05$} & {$0.0062$} \\
\rowcolor{gray!20} \cellcolor{white} & \textbf{SBA-Mamba (Ours)} & {$\mathbf{0.681 \pm 0.0036}$} & {$\mathbf{0.798 \pm 0.0024}$} & {$\mathbf{10.918 \pm 1.1289}$} & {$\mathbf{0.032 \pm 0.0011}$} & {$\mathbf{0.029 \pm 0.0009}$} & {---} & {$0.0045$} \\
\bottomrule
\end{tabular}
}
\label{tab:palm}
\end{table*}

\begin{table*}[!t]
\centering
\caption{Performance Comparisons on ISIC-2016\&PH$^2$. Results are reported as mean $\pm$ sample standard deviation over five runs. {The $p$-values compare each method with SBA-Mamba on IoU using two-sided Welch's $t$-tests.} SBA-Mamba achieves the best segmentation metrics and trustworthiness metrics. Best results are \textbf{bold}. The second-best results are \underline{underlined}.}
\resizebox{\textwidth}{!}{\begin{tabular}{clccccccc}
\toprule
& \multirow{2}{*}{Method} & \multicolumn{3}{c}{Segmentation Accuracy} & \multicolumn{2}{c}{Trustworthiness} & \multicolumn{2}{c}{{Statistical}} \\
\cmidrule(r){3-5} \cmidrule{6-7} \cmidrule(l){8-9}
& & IoU$\uparrow$ & DICE$\uparrow$ & HD95$\downarrow$ & BS$\downarrow$ & ECE$\downarrow$ & {$p$-value} & {\makecell{Significance\\95\% CI}} \\
\midrule
\multirow{3}{*}{\rotatebox{90}{FCNs}}
& U-Net $_{\text{(MICCAI'15, \cite{ronneberger2015unet})}}$ & {$0.804 \pm 0.0216$} & {$0.889 \pm 0.0155$} & {$3.546 \pm 1.2559$} & {$0.059 \pm 0.0069$} & {$0.045 \pm 0.0055$} & {$<0.05$} & {$0.0268$} \\
& UNet++ $_{\text{(MICCAIW'18, \cite{zhou2018unet++})}}$ & {$0.827 \pm 0.0067$} & {$0.903 \pm 0.0040$} & {$2.450 \pm 0.4324$} & {$0.052 \pm 0.0033$} & {$0.041 \pm 0.0056$} & {$<0.05$} & {$0.0083$} \\
& UNeXt $_{\text{(MICCAI'22, \cite{valanarasu2022unext})}}$ & {$0.800 \pm 0.0172$} & {$0.885 \pm 0.0127$} & {$3.600 \pm 1.3385$} & {$0.063 \pm 0.0064$} & {$0.053 \pm 0.0067$} & {$<0.05$} & {$0.0214$} \\

\midrule
\multirow{5}{*}{\rotatebox{90}{Transformers}}
& MedT $_{\text{(MICCAI'21, \cite{valanarasu2021medT})}}$ & {$0.833 \pm 0.0095$} & {$0.907 \pm 0.0064$} & {$2.313 \pm 0.3846$} & {$0.050 \pm 0.0043$} & {$0.039 \pm 0.0058$} & {$<0.05$} & {$0.0118$} \\
& Swin-Unet $_{\text{(ECCVW'23, \cite{Cao_2023_swinunet})}}$ & {$0.742 \pm 0.0134$} & {$0.848 \pm 0.0095$} & {$7.656 \pm 3.2906$} & {$0.080 \pm 0.0041$} & {$0.060 \pm 0.0032$} & {$<0.05$} & {$0.0166$} \\
& EfficientViT $_{\text{(ICCV'23, \cite{cai2023efficientvit})}}$ & {$0.820 \pm 0.0103$} & {$0.899 \pm 0.0065$} & {$2.810 \pm 0.5051$} & {$0.053 \pm 0.0039$} & {$0.039 \pm 0.0039$} & {$<0.05$} & {$0.0128$} \\
& XBound-Former $_{\text{(TMI'23, \cite{wang2023xbound})}}$ & {$0.823 \pm 0.0062$} & {$0.901 \pm 0.0037$} & {$2.800 \pm 0.0894$} & {$0.055 \pm 0.0027$} & {$0.064 \pm 0.0028$} & {$<0.05$} & {$0.0077$} \\
& TransUNet $_{\text{(MedIA'24, \cite{chen2024transunet})}}$ & {$0.811 \pm 0.0116$} & {$0.893 \pm 0.0070$} & {$3.022 \pm 0.2529$} & {$0.059 \pm 0.0053$} & {$0.048 \pm 0.0090$} & {$<0.05$} & {$0.0144$} \\

\midrule
\multirow{3}{*}{\rotatebox{90}{~~~~~~{SAMs}}}
& {SAM $_{\text{(ICCV’23, \cite{SAM})}}$} & {$0.828 \pm 0.0061$} & {$0.904 \pm 0.0040$} & {$2.393 \pm 0.4859$} & {$0.051 \pm 0.0014$} & {$0.037 \pm 0.0011$} & {$<0.05$} & {$0.0076$} \\
& {MedSAM $_{\text{(NC’24, \cite{ma2024medSAM})}}$}  & {$0.836 \pm 0.0038$} & {$0.908 \pm 0.0022$} & {$2.817 \pm 0.0805$} & {$0.049 \pm 0.0016$} & {$0.038 \pm 0.0035$} & {$<0.05$} & {$0.0047$} \\
& {SAM2  $_{\text{(ICLR’25, \cite{ICLR2025_SAM2})}}$} & {$0.835 \pm 0.0162$} & {$0.909 \pm 0.0095$} & {$2.162 \pm 0.0860$} & {$0.049 \pm 0.0060$} & {$0.040 \pm 0.0061$} & {$<0.05$} & {$0.0201$} \\

\midrule
\multirow{9}{*}{\rotatebox{90}{Mambas}}
& GrootVL $_{\text{(NeurIPS'24, \cite{xiao2024grootvl})}}$ & {$0.829 \pm 0.0065$} & {$0.905 \pm 0.0041$} & {$2.911 \pm 0.9839$} & {$0.050 \pm 0.0023$} & {$0.035 \pm 0.0019$} & {$<0.05$} & {$0.0080$} \\
& VM-UNet $_{\text{(ACM TOMM'25, \cite{ruan2024vm})}}$ & {$0.838 \pm 0.0133$} & {$0.910 \pm 0.0081$} & {$\underline{2.090 \pm 0.3124}$} & {$0.047 \pm 0.0056$} & {$0.033 \pm 0.0058$} & {$<0.05$} & {$0.0165$} \\
& CCViM $_{\text{(TMI'25, \cite{Zhu_2025TMI_CCViM})}}$ & {$0.831 \pm 0.0109$} & {$0.906 \pm 0.0061$} & {$2.329 \pm 0.2197$} & {$0.049 \pm 0.0033$} & {$0.036 \pm 0.0027$} & {$<0.05$} & {$0.0135$} \\
& EfficientViM $_{\text{(CVPR'25, \cite{Lee_2025_EfficientViM})}}$ & {$0.828 \pm 0.0124$} & {$0.904 \pm 0.0075$} & {$2.904 \pm 1.4100$} & {$0.049 \pm 0.0043$} & {$0.035 \pm 0.0029$} & {$<0.05$} & {$0.0154$} \\
& MambaVision $_{\text{(CVPR'25, \cite{Hatamizadeh_2025_MambaVision})}}$ & {$0.823 \pm 0.0119$} & {$0.902 \pm 0.0072$} & {$2.848 \pm 0.3296$} & {$0.052 \pm 0.0036$} & {$0.037 \pm 0.0041$} & {$<0.05$} & {$0.0148$} \\
& GroupMamba $_{\text{(CVPR'25, \cite{shaker2025groupmamba})}}$ & {$0.838 \pm 0.0074$} & {$0.910 \pm 0.0045$} & {$2.405 \pm 0.3165$} & {$0.051 \pm 0.0026$} & {$0.046 \pm 0.0028$} & {$<0.05$} & {$0.0092$} \\
& Samba $_{\text{(CVPR'25, \cite{He_2025_Samba})}}$ & {$0.840 \pm 0.0059$} & {$0.911 \pm 0.0041$} & {$2.245 \pm 0.4403$} & {$\underline{0.046 \pm 0.0034}$} & {$\underline{0.032 \pm 0.0045}$} & {$<0.05$} & {$0.0073$} \\
& DefMamba $_{\text{(CVPR'25, \cite{Liu_2025_DefMamba})}}$ & {$\underline{0.841 \pm 0.0050}$} & {$\underline{0.912 \pm 0.0031}$} & {$2.187 \pm 0.3864$} & {$0.047 \pm 0.0033$} & {$0.039 \pm 0.0062$} & {$<0.05$} & {$0.0062$} \\
& {Switch-UMamba $_{\text{(MedIA'26, \cite{zhang2026switch})}}$}  & {$0.829 \pm 0.0109$} & {$0.903 \pm 0.0067$} & {$4.808 \pm 0.5722$} & {$0.051 \pm 0.0024$} & {$0.042 \pm 0.0050$} & {$<0.05$} & {$0.0135$} \\
\rowcolor{gray!20} \cellcolor{white} & \textbf{SBA-Mamba (Ours)} & {$\mathbf{0.859 \pm 0.0014}$} & {$\mathbf{0.923 \pm 0.0012}$} & {$\mathbf{1.764 \pm 0.3851}$} & {$\mathbf{0.040 \pm 0.0008}$} & {$\mathbf{0.030 \pm 0.0012}$} & {---} & {$0.0017$} \\
\bottomrule
\end{tabular}
}
\label{tab:isic}
\end{table*}

\subsubsection{Input-Resolution Sensitivity Analysis}
{To examine the effect of input resolution on DCA segmentation, we additionally evaluate the compared methods at $512\times512$ on FundusDCA, as shown in Table~\ref{tab:compare_dca_512}.
Compared with $256\times256$, SBA-Mamba exhibits a slight decrease in IoU and marginal increases in BS and ECE, while mean DICE remains unchanged.
Nevertheless, SBA-Mamba achieves the best results across all five segmentation accuracy and trustworthiness metrics at $512\times512$.
Other methods exhibit varying responses to the increased resolution, with improvements in some metrics and declines in others.
This may be because although higher-resolution inputs preserve finer spatial details, local variations around ambiguous lesion boundaries may affect pixel-wise confidence estimates without improving lesion delineation.
Higher resolution also substantially requires computational cost, with GFLOPs rising from 10.551 to 42.199.
We therefore adopt $256\times256$ as the default input resolution in all experimental settings.}

\subsubsection{Cross-task Validation}
To further assess the generalization capability of the proposed method, we conduct cross-dataset validation on two additional lesion segmentation benchmarks featuring varied lesion shapes and ambiguous boundaries, as shown in  Tables~\ref{tab:isic} and~\ref{tab:palm}. {Statistical significance tests in Tables~\ref{tab:isic} and~\ref{tab:palm} verify that SBA-Mamba achieves significantly better segmentation performance than the competitive methods ($p<0.05$), further supporting its effectiveness across different lesion segmentation tasks.}

\noindent \textbf{PALM Dataset.}

Table~\ref{tab:palm} presents the segmentation accuracy and trustworthiness results on PALM. SBA-Mamba obtains the best results across all five metrics, with an IoU of {0.681}, DICE of {0.798}, HD95 of {10.918}, BS of {0.032}, and ECE of {0.029}. 
{Compared with GroupMamba~\cite{shaker2025groupmamba}, the previous best-performing method on this dataset, SBA-Mamba improves IoU by 1.2 percentage points and DICE by 1.4 percentage points, while reducing HD95 by 4.042, BS by 0.002, and ECE by 0.001.}
These improvements are achieved with 62.7\% fewer parameters and 55.6\% fewer GFLOPs.
{Among the evaluated segmentation foundation models, MedSAM~\cite{ma2024medSAM} achieves the highest IoU and DICE, which SBA-Mamba further improves by 5.4 and 3.3 percentage points, respectively.} These results further support the effectiveness of SBA-Mamba and the adaptability of its multi-phase dynamic scanning strategy across different lesion segmentation tasks.

\noindent \textbf{ISIC-2016\&PH$^2$ Dataset.} The results on this benchmark demonstrate that SBA-Mamba achieves the best segmentation accuracy and trustworthiness among all compared methods. 
Compared with DefMamba~\cite{Liu_2025_DefMamba}, the second-best method in terms of IoU and DICE, SBA-Mamba improves these metrics by {1.8} and {1.1} percentage points, respectively. It also reduces HD95 from {2.187 to 1.764}, BS from {0.047 to 0.040}, and ECE from {0.039 to 0.030}, while using only 33.5\% of DefMamba's parameters and 96.6\% of its GFLOPs.
These improvements suggest the benefits of our proposed multi-phase dynamic scanning, which leverages global and pixel-wise semantics to adapt scanning paths across phases, over the raster-prior-guided deformable scanning of DefMamba~\cite{Liu_2025_DefMamba}.
{Among the evaluated segmentation foundation models, MedSAM~\cite{ma2024medSAM} achieves the highest IoU, while SAM2~\cite{ICLR2025_SAM2} achieves the highest DICE. SBA-Mamba exceeds these results by 2.3 and 1.4 percentage points, respectively.}
These findings further support the effectiveness of SBA-Mamba in segmenting lesions with diverse shapes and ambiguous boundaries across different tasks.
{Moreover, SBA-Mamba achieves superior performance on PH$^2$ without further fine-tuning after training on ISIC-2016, providing evidence of its cross-dataset generalization ability.}

\subsection{Ablation Studies}

\subsubsection{Major Component Analysis}
To evaluate the contributions of DSGS and {the two key steps of SGDS, namely adaptive multi-phase scan adjustment (AMSA) and multi-phase patch ensemble (MPE)}, we conduct ablation experiments on the FundusDCA dataset, as shown in Table~\ref{tab:ablation}.
The baseline uses a fixed, repetitive raster flattening strategy (similar to VM-UNet~\cite{ruan2024vm}). 
Replacing the raster scanning strategy in the baseline with DSGS boosts the IoU from 0.665 to 0.689 and the DICE from 0.794 to 0.812, while simultaneously decreasing HD95 from 6.203 to 4.502, BS from 0.033 to 0.029, and ECE from 0.030 to 0.026.
{Further incorporating DSGS and AMSA retains only the final phase output, achieving an IoU of 0.688 and a DICE of 0.810, with an HD95 of 4.763, a BS of 0.028, and an ECE of 0.025.  
These results suggest that the ability of a single scan path to capture the uncertain lesion shapes is limited by disrupted 2D topological continuity, highlighting the need for MPE to aggregate features across phases.}
Moreover, {incorporating AMSA and MPE without DSGS}, improves IoU and DICE over the baseline to 0.681 and 0.806, respectively, while reducing HD95 to 4.999, BS to 0.030, and ECE to 0.026. 
Lastly, incorporating all components forms the complete SBA-Mamba, which achieves an IoU of 0.705 and a DICE of 0.822, with an HD95 of 4.359, a BS of 0.026, and an ECE of 0.023.
The ablation validates the effectiveness of all three major components.

\begin{figure*}
\centerline{\includegraphics[width=1\textwidth]{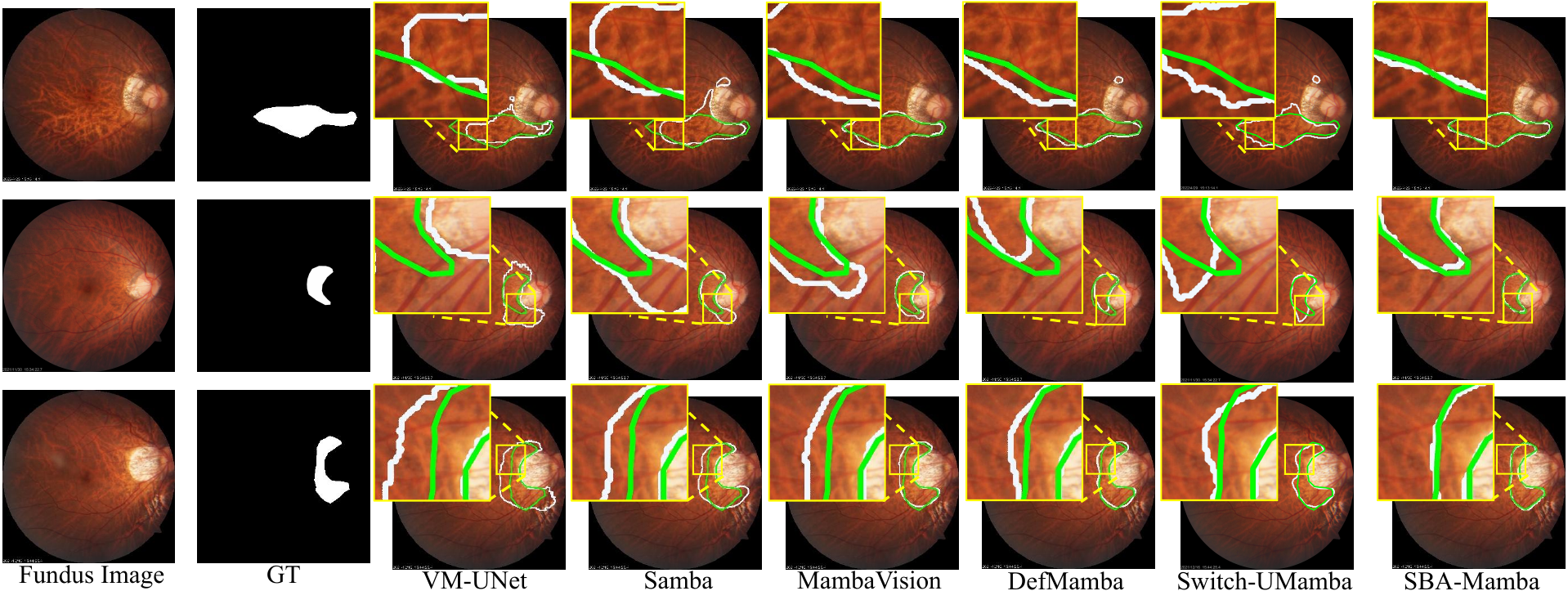}}
    \caption{Visual comparisons with previous Mamba-based models on the FundusDCA dataset. Green and white contours denote ground-truth and predicted segmentation, respectively.} 
	\label{fig:vizDCA}
\end{figure*}

\begin{figure*}
\centerline{\includegraphics[width=1\textwidth]{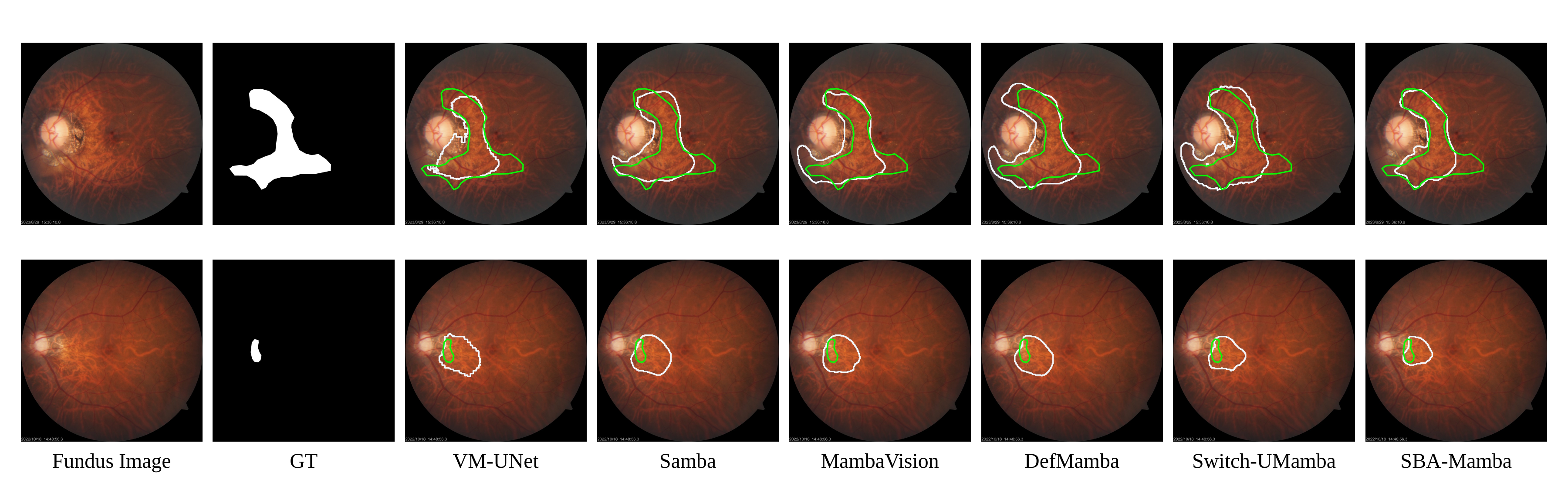}}
    \caption{Visual comparisons for failure cases with previous Mamba-based models on the FundusDCA dataset. Green and white contours denote ground-truth and predicted segmentation, respectively.} 
	\label{fig:failure_case}
\end{figure*}

\begin{table}[!t]
\centering
\caption{Major Component Analysis of SBA-Mamba on the FundusDCA dataset. Best results are \textbf{bold}.}
\resizebox{\linewidth}{!}{
\begin{tabular}{cccccccc}
\toprule
\multirow{2}{*}{DSGS} & \multicolumn{2}{c}{SGDS} & \multicolumn{3}{c}{Segmentation} & \multicolumn{2}{c}{Trustworthiness} \\
\cmidrule(lr){2-3} \cmidrule(r){4-6} \cmidrule{7-8}
& {AMSA} & {MPE} & IoU $\uparrow$ & DICE $\uparrow$ & HD95 $\downarrow$ & BS $\downarrow$ & ECE $\downarrow$ \\
\midrule
\ding{55} & \ding{55} & \ding{55} & 0.665 & 0.794 & 6.203 & 0.033 & 0.030 \\
$\checkmark$ & \ding{55} & \ding{55} & 0.689 & 0.812 & 4.502 & 0.029 & 0.026 \\
{$\checkmark$} & {$\checkmark$} & {\ding{55}} & {0.688} & {0.810} & {4.763} & {0.028} & {0.025} \\
\ding{55} & $\checkmark$ & $\checkmark$  & 0.681 & 0.806 & 4.999 & 0.030 & 0.026\\
$\checkmark$ & $\checkmark$ & $\checkmark$ & \textbf{0.705} & \textbf{0.822} & \textbf{4.359} & \textbf{0.026} & \textbf{0.023} \\
\bottomrule
\end{tabular}
}
\label{tab:ablation}
\end{table}

\begin{table}[!t]
\centering
\caption{Ablation of SGDS Phase Count $N$ on the FundusDCA dataset. Best results are \textbf{bold}.}
\resizebox{\linewidth}{!}{
\begin{tabular}{lccccc}
\toprule
\multirow{2}{*}{Method} & \multicolumn{3}{c}{Segmentation} & \multicolumn{2}{c}{Trustworthiness} \\
\cmidrule(r){2-4} \cmidrule{5-6}
 & IoU $\uparrow$ & DICE $\uparrow$ & HD95 $\downarrow$ & BS $\downarrow$ & ECE $\downarrow$ \\
\midrule
SBA-Mamba$_{\text{Raster},N=1,\,{d=C'/N}}$ & 0.660 & 0.790 & 5.849 & 0.032 & 0.028 \\
SBA-Mamba$_{\text{Raster},N=2,\,{d=C'/N}}$ & 0.670 & 0.799 & 5.257 & 0.032 & 0.029 \\
SBA-Mamba$_{\text{Raster},N=4,\,{d=C'/N}}$ & 0.681 & 0.806 & 4.999 & 0.030 & 0.026 \\
SBA-Mamba$_{\text{Raster},N=8,\,{d=C'/N}}$ & 0.626 & 0.766 & 8.524 & 0.033 & 0.027 \\
\midrule \midrule
SBA-Mamba$_{N=1,\,{d=C'/N}}$ & 0.671 & 0.798 & 5.906 & 0.031 & 0.027 \\
SBA-Mamba$_{N=2,\,{d=C'/N}}$ & 0.678 & 0.804 & 4.951 & 0.030 & 0.026 \\
SBA-Mamba$_{N=4,\,{d=C'/N}}$ & \textbf{0.705} & \textbf{0.822} & \textbf{4.359} & \textbf{0.026} & \textbf{0.023} \\
SBA-Mamba$_{N=8,\,{d=C'/N}}$ & 0.680 & 0.805 & 5.265 & 0.029 & 0.026 \\
\midrule \midrule
{SBA-Mamba$_{N=1,\,d=C'/4}$} & {0.662} & {0.793} & {6.755} & {0.032} & {0.029} \\
{SBA-Mamba$_{N=2,\,d=C'/4}$} & {0.669} & {0.797} & {7.428} & {0.032} & {0.030} \\
{SBA-Mamba$_{N=4,\,d=C'/4}$} & {\textbf{0.705}} & {\textbf{0.822}} & {\textbf{4.359}} & {\textbf{0.026}} & {\textbf{0.023}} \\
{SBA-Mamba$_{N=8,\,d=C'/4}$} & {0.686} & {0.810} & {4.737} & {0.029} & {0.025} \\
\bottomrule
\end{tabular}
}
\label{tab:phase_width}
\end{table}

\begin{table}[!t]
\centering
\caption{Performance Comparison of Different Scanning Strategies on FundusDCA dataset. Best results are \textbf{bold}.}
\resizebox{\linewidth}{!}{
\begin{tabular}{lccccc}
\toprule
\multirow{2}{*}{Method}& \multicolumn{3}{c}{Segmentation} & \multicolumn{2}{c}{Trustworthiness} \\
\cmidrule(r){2-4} \cmidrule{5-6}
 & IoU $\uparrow$ & DICE $\uparrow$ & HD95 $\downarrow$ & BS $\downarrow$ & ECE $\downarrow$ \\ 
\midrule
Baseline & 0.665 & 0.794 & 6.203 & 0.033 & 0.030 \\ 
+ GrootVL$_{\text{(NeurIPS’24,\cite{xiao2024grootvl})}}$ & 0.670 & 0.799 & 5.494 & 0.032 & 0.029 \\ 
+ CCViM$_{\text{(TMI’25,\cite{Zhu_2025TMI_CCViM})}}$ & 0.671 & 0.798 & 5.217 & 0.031 & 0.027 \\ 
+ MambaIRv2$_{\text{(CVPR’25,\cite{guo2025mambairv2})}}$ & 0.672 & 0.799 & 5.112 & 0.029 & 0.025 \\ 
+ DefMamba$_{\text{(CVPR’25,\cite{Liu_2025_DefMamba})}}$ & 0.681 & 0.806 & 5.008 & 0.030 &  0.027 \\ 
+
{Switch-UMamba $_{\text{(MedIA'26, \cite{zhang2026switch})}}$}& {0.680} & {0.805} & {5.117} & {0.029} & {0.028} \\
+ SGDS (SBA-Mamba) & \textbf{0.705} & \textbf{0.822} & \textbf{4.359} & \textbf{0.026} & \textbf{0.023} \\ 
\bottomrule
\end{tabular}
}\label{tab:scanning_comparison}
\end{table}

\begin{table}[!t]
\centering
\caption{{Performance comparison of CBAM and DSGS on the FundusDCA dataset. Best results are in \textbf{bold}.}}
\resizebox{\linewidth}{!}{
\begin{tabular}{lccccc}
\toprule
\multirow{2}{*}{Method}& \multicolumn{3}{c}{Segmentation} & \multicolumn{2}{c}{Trustworthiness} \\
\cmidrule(r){2-4} \cmidrule{5-6}
 & IoU $\uparrow$ & DICE $\uparrow$ & HD95 $\downarrow$ & BS $\downarrow$ & ECE $\downarrow$ \\ 
\midrule
Baseline & 0.665 & 0.794 & 6.203 & 0.033 & 0.030 \\ 
{+ CBAM} & {0.677} & {0.803} & {5.435} & {0.031} & {0.028}\\
+ DSGS & \textbf{0.689} & \textbf{0.812} & \textbf{4.502} & \textbf{0.029} & \textbf{0.026} \\ 
\bottomrule
\end{tabular}
}\label{tab:cbam_comparison}
\end{table}

\begin{table}[!t]
\centering
\setlength{\tabcolsep}{1pt}

\caption{Comparison of different sorting strategies for Dual-Semantic-Guided Scanning (DSGS) Block. Best results are \textbf{bold}. The second-best results are \underline{underlined}.}
\label{tab:sorting_comparison}
\begin{tabular}{lccccc}
\toprule
\multirow{2}{*}{Sorting Strategy} &
\multicolumn{3}{c}{Segmentation} &
\multicolumn{2}{c}{Trustworthiness} \\
\cmidrule(r){2-4} \cmidrule{5-6}
&
IoU $\uparrow$ &
DICE $\uparrow$ &
HD95 $\downarrow$ &
BS $\downarrow$ &
ECE $\downarrow$ \\
\midrule
Baseline & 0.665 & 0.794 & 6.203 & 0.033 & 0.030 \\ 
Hard Sort                   & 0.609 & 0.751 & 8.694&  0.038 & 0.034 \\
SoftSort                    & \underline{0.688} & \underline{0.810} & 5.582 & 0.030 & 0.027 \\
Gumbel--Sinkhorn            & 0.676 & 0.803 & \underline{4.852} & \underline{0.028} & \underline{0.025}\\
Surrogate Gradient Approximation  & \textbf{0.705} & \textbf{0.822} & \textbf{4.359} & \textbf{0.026} & \textbf{0.023} \\
\bottomrule
\end{tabular}
\end{table}

\subsubsection{Analysis the Number of SGDS Phases $N$}
We investigate the effect of the number of SGDS phases $N$ on FundusDCA, {with the per-phase channel width set to $d=C'/N$}. As shown in Table~\ref{tab:phase_width}, `SBA-Mamba$_{\text{Raster}}$' employs repetitive raster scanning, whereas SBA-Mamba incorporates DSGS for dynamic scanning. Both configurations exhibit similar performance trends, with IoU and DICE increasing from $N=1$ to $N=4$ and declining at $N=8$.

{To distinguish the effect of the phase count from that of per-phase feature dimensionality, we conduct controlled experiments with a fixed channel width of $d=C'/4$ across different values of $N$.
As shown in Table~\ref{tab:phase_width}, IoU and DICE progressively improve from $N=1$ to $N=4$, with $N=4$ achieving the best results. However, increasing $N$ to 8 leads to performance degradation.
At $N=8$, increasing the per-phase width from $d=C'/8$ to $d=C'/4$ improves IoU from 0.680 to 0.686 and DICE from 0.805 to 0.810, yet both remain below the corresponding values of 0.705 and 0.822 at $N=4$.
These results indicate that excessive scanning phases may introduce redundant feature interactions and degrade segmentation performance, even when per-phase feature dimensionality is held constant.}

\subsubsection{Segmentation Performance Comparison of Different Scanning Strategies}

We replace the raster scanning in the baseline with the strategies used in GrootVL~\cite{xiao2024grootvl}, CCViM~\cite{Zhu_2025TMI_CCViM}, MambaIRv2~\cite{guo2025mambairv2}, DefMamba~\cite{Liu_2025_DefMamba}, {Switch-UMamba~\cite{zhang2026switch}} and our SGDS, to directly compare these scanning strategies. As shown in Table~\ref{tab:scanning_comparison}, SGDS achieves the best results across all metrics, including an IoU of {0.705}, DICE of {0.822}, HD95 of {4.359}, BS of {0.026}, and ECE of {0.023}.
Compared with the second-best-performing scanning strategy employed in DefMamba~\cite{Liu_2025_DefMamba}, SGDS improves IoU and DICE by 2.4 and 1.6 percentage points, reduces HD95 by 0.649, and lowers BS and ECE from 0.030 to 0.026 and from 0.027 to 0.023, respectively. These results demonstrate the superiority of the proposed multi-phase dynamic scanning strategy for accurate and reliable DCA segmentation.

\begin{table}[!t]
    \centering
    \setlength{\tabcolsep}{1 pt}
    \caption{Plug-and-play integration of SGDS into state-of-the-art Mamba-based segmentation architectures on FundusDCA. 
     $\dag$ denotes that the model designs its own scanning strategy, unlike others that rely on default raster scan.}
    \resizebox{\linewidth}{!}{\begin{tabular}{lccccc}
    \toprule
    \multirow{2}{*}{Method} & \multicolumn{3}{c}{Segmentation} & \multicolumn{2}{c}{Trustworthiness} \\
    \cmidrule(r){2-4} \cmidrule{5-6}
     & IoU $\uparrow$ &  DICE $\uparrow$ & HD95 $\downarrow$ & BS $\downarrow$ & ECE $\downarrow$ \\ 
        \midrule
        $^\dag$GrootVL $_{\text{(NeurIPS’24,\cite{xiao2024grootvl})}}$  &  0.610 &  0.754  & 8.974 & 0.036 & 0.028 \\ 
        \quad+  SGDS  &  \textbf{0.684} & \textbf{0.808}  &  \textbf{5.374} & \textbf{0.028} & \textbf{0.023} \\ 
        \midrule
        $^\dag$CCViM $_{\text{(TMI’25,\cite{Zhu_2025TMI_CCViM})}}$ &  0.652 &  0.783  & 6.427 & 0.033 & 0.030 \\ 
        \quad+  SGDS  &  \textbf{0.671} &  \textbf{0.798} &  \textbf{5.700} & \textbf{0.032} & \textbf{0.029}\\ 
        \midrule
        EfficientViM  $_{\text{(CVPR’25,\cite{Lee_2025_EfficientViM})}}$ &  0.643 & 0.777  & 6.831 &  0.033 & 0.027 \\ 
        \quad+  SGDS  &  \textbf{0.659} & \textbf{0.790}  & \textbf{6.441} &  \textbf{0.030} & \textbf{0.026}  \\ 
        \midrule
        MambaVision  $_{\text{(CVPR’25,\cite{Hatamizadeh_2025_MambaVision})}}$  &  0.674 & 0.800 & 5.331 & 0.031 & 0.026 \\ 
        \quad +  SGDS & \textbf{0.689}  & \textbf{0.811}   & \textbf{5.308} &\textbf{0.027} & \textbf{0.023}\\ 
        \midrule
        GroupMamba $_{\text{(CVPR’25,\cite{shaker2025groupmamba})}}$  &  0.653 & 0.786  & 6.845 &  0.033 & 0.029 \\ 
        \quad +  SGDS & \textbf{0.693}  & \textbf{0.814}   & \textbf{5.303} & \textbf{0.028} & \textbf{0.025} \\ 
        \midrule
        $^\dag$Samba $_{\text{(CVPR’25,\cite{He_2025_Samba})}}$ &  0.641 & 0.776  & 7.865 & 0.033 & 0.028  \\ 
        \quad +  SGDS  &\textbf{0.687} & \textbf{0.811}  & \textbf{5.047} & \textbf{0.029} & \textbf{0.025} \\ 
        \midrule
        $^\dag$DefMamba $_{\text{(CVPR’25,\cite{Liu_2025_DefMamba})}}$ & 0.677   &  0.803 & 5.163 & 0.030 & 0.026 \\ 
        \quad+  SGDS  &\textbf{0.692}  &  \textbf{0.813} & \textbf{4.414} & \textbf{0.029} & \textbf{0.025} \\ 
        \midrule
        {$^\dag$  Switch-UMamba $_{\text{(MedIA'26, \cite{zhang2026switch})}}$} & {$0.680$} & {$0.802$} & {$9.049$} & {$0.029$}  & {$0.025 $} \\ 
        {\quad+  SGDS}  & {\textbf{0.696}} & {\textbf{0.817}} & {\textbf{4.713}} & {\textbf{0.027}} & {\textbf{0.023}} \\ 
    \bottomrule
    \end{tabular}
    }
    \label{tab:SGDS_PlugandPlay}
\end{table}

\subsubsection{{Comparative Evaluation of DSGS and CBAM}}
{To clarify the distinction between DSGS and CBAM, we evaluate their respective effects within the same baseline architecture. Since CBAM does not determine the scanning order, its reweighted features are subsequently processed using the original raster scanning strategy. DSGS instead adopts the proposed semantic-guided dynamic scanning. The two configurations are denoted as `+CBAM' and `+DSGS'. 
As shown in Table~\ref{tab:cbam_comparison}, both variants improve the baseline performance, while DSGS outperforms CBAM across all evaluated metrics.
Specifically, DSGS improves IoU from 0.677 to 0.689 and DICE from 0.803 to 0.812, while reducing HD95 from 5.435 to 4.502, BS from 0.031 to 0.029, and ECE from 0.028 to 0.026.
Moreover, incorporating AMSA and MPE alongside DSGS further improves IoU and DICE from 0.689 and 0.812 to 0.705 and 0.822, respectively.
These findings highlight the advantage of DSGS over conventional feature reweighting through semantic-guided scanning, particularly in distinguishing ambiguous DCA lesion boundaries.}

\subsubsection{SGDS as a Plug-and-Play Tool} 

We further investigate the efficiency and compatibility of our proposed SGDS by integrating it into several state-of-the-art Mamba-based segmentation architectures on the FundusDCA dataset. For each architecture, we replace its original scanning mechanism with SGDS. 
Table \ref{tab:SGDS_PlugandPlay} shows that SGDS consistently enhances segmentation performance across all models. 
Specifically, it improves IoU by {1.5--7.4} percentage points, DICE by {1.0--5.4} percentage points, and reduces HD95 by {0.023--4.336}, BS by {0.001--0.008}, and ECE by {0.001--0.005}.
These results underscore the strong plug-and-play compatibility and broad applicability of SGDS across various Mamba-style backbones.

\subsubsection{Analysis of Sorting Strategies}

{

We investigate different sorting strategies within DSGS on FundusDCA. For a controlled comparison, we vary the token-ranking and gradient propagation strategies in SBA-Mamba while keeping the remaining architecture and training settings unchanged. The baseline with fixed raster scanning is also included for reference. 
        
As shown in Table~\ref{tab:sorting_comparison}, the adopted surrogate gradient approximation achieves the best results across all five evaluation metrics, with an IoU of 0.705, DICE of 0.822, HD95 of 4.359, BS of 0.026, and ECE of 0.023. Compared with SoftSort, it improves IoU and DICE by 1.7 and 1.2 percentage points, respectively, while reducing HD95 by 1.223. It also reduces both BS and ECE by 0.002 compared with Gumbel--Sinkhorn.}

{These results highlight the benefits of combining hard ranking in the forward pass with surrogate gradient approximation during backpropagation. 
Specifically, conventional Hard Sort prevents gradients from propagating through the discrete ranking indices to the significance scores. SoftSort enables differentiable optimization through a soft permutation, but the resulting weighted combinations of tokens may weaken the distinction between lesion and non-lesion features around ambiguous boundaries. Gumbel--Sinkhorn also employs a differentiable relaxation, with stochastic perturbations that may introduce additional variabiliity into the generated scanning paths.
In comparison, our approach preserves discrete token ordering and spatial positions in the forward pass while assigning gradients to the significance scores during backpropagation. This provides a gradient signal for optimizing the significance map without relaxing the forward ranking operation.}

\subsection{Qualitative Analysis}
\subsubsection{Visual Comparison}

To intuitively demonstrate the superiority of our SBA-Mamba, we provide the visual comparisons with representative deep segmentation networks and SOTA mamba-based networks on the FundusDCA dataset, as shown in Fig.~\ref{fig:intro_viz} and Fig.~\ref{fig:vizDCA}, respectively. SBA-Mamba produces more accurate segmentation results, whose predicted contours are more closely aligned with the ground truth. The proposed model performs particularly well in handling DCA with large variations in shapes and ambiguous boundaries, \eg, evidenced in the zoomed-in sections of the images, clearly highlighting its superior ability. 
The visualizations complement the quantitative analysis in Table ~\ref{tab:compare_dca}, showing the leading performance on the FundusDCA dataset.

\subsubsection{Visualization of Significance Map}

\begin{figure}
\centerline{
\includegraphics[width=\linewidth]{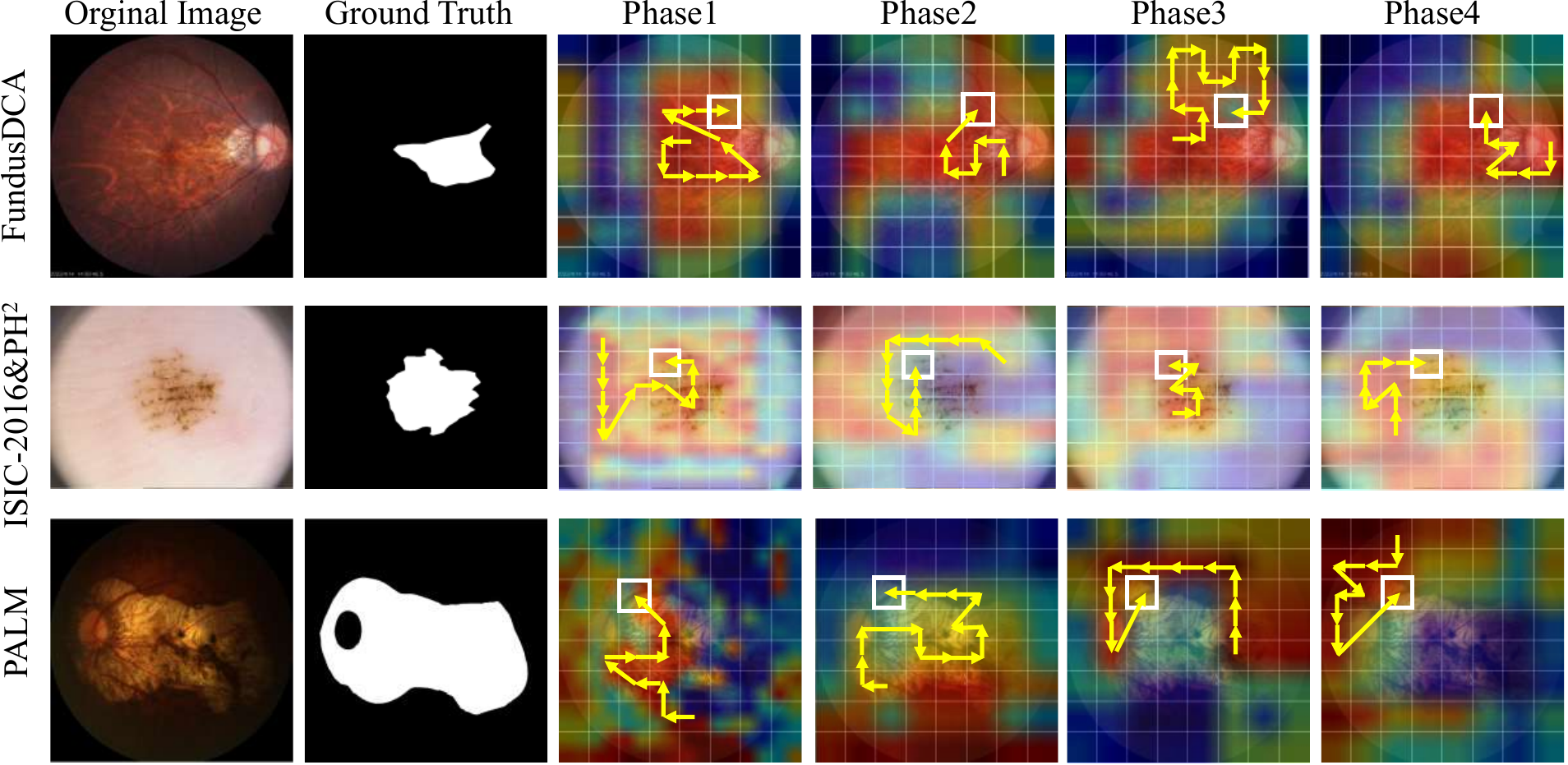}}
\caption{Visualization of significance map and corresponding SGDS scans for four phases in the SGDS module, processing from the \red{reddest} patch to the {bluest} patch. Features are aggregated along yellow arrows toward the white-boxed patch.} 
\label{fig:viz_scan}
\end{figure}

We visualize the generated significance maps of the four phases with corresponding scan paths of the SGDS module in Fig. ~\ref{fig:viz_scan}. The significance maps are normalized to grayscale and rendered with the Jet colormap for clarity. As shown, SBA-Mamba generates distinct scan paths across phases. The diversity of scan paths demonstrates that SGDS preserves 2D topological continuity through multi-phase dynamic scanning. Moreover, SGDS groups semantically similar patches along the scan path, enhancing their interactions and mitigating information decay during long-sequence propagation.

\subsubsection{{Visualization of Reliability Diagrams}}

\begin{figure}
\centerline{
\includegraphics[width=\linewidth]{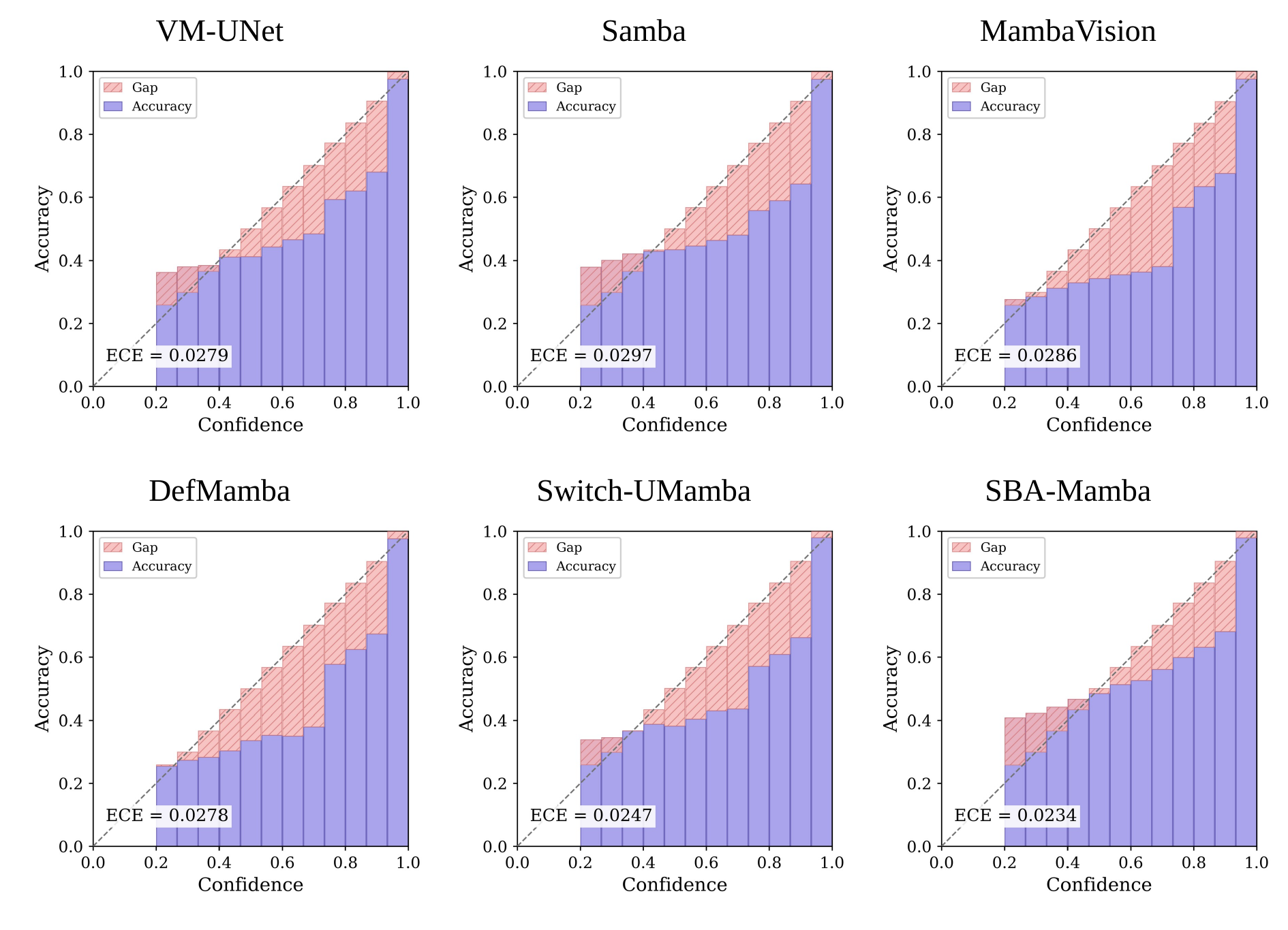}}
\caption{{The reliability diagrams of VM-UNet, Samba, MambaVision, DefMamba, Switch-UMamba and the proposed SBA-Mamba based on ECE on FundusDCA Dataset.}} 
\label{fig:viz_CaliAna}
\end{figure}

{We further analyze the calibration of SBA-Mamba and five representative Mamba-based models through reliability diagrams on FundusDCA dataset, as shown in Fig.~\ref{fig:viz_CaliAna}. The diagrams illustrate the agreement between prediction confidence and accuracy, with smaller gaps indicating better calibration. SBA-Mamba achieves the lowest ECE of 0.023, compared with 0.025--0.030 for the competitive methods, boosting the calibration of DCA segmentation on FundusDCA dataset. These results support the effectiveness of  SBA-Mamba in producing better-calibrated DCA segmentation predictions on FundusDCA Dataset.}

{\section{Failure-mode Analysis}}
{It is also important to analyze the limitations of the model, and thus we show two failure cases of DCA segmentation in Fig.~\ref{fig:failure_case}. We can observe that the segmentation results exhibit incomplete lesion coverage and over-segmentation due to highly ambiguous boundaries between lesions and surrounding tissue, together with the small size of some lesions. Discriminative boundary features can be easily lost during repeated downsampling, making accurate lesion delineation difficult. First, increasing the model capacity and expanding the training dataset may improve the ability to distinguish these challenging regions, but this would increase computational costs and require additional data collection. Second, more advanced training strategies, such as self-supervised and semi-supervised learning, could help the model learn more diverse features and improve its generalization ability.}

\section{Conclusion}
In this paper, we propose SBA-Mamba, a novel method for precise and reliable DCA lesion segmentation in fundus images based on multi-phase dynamic scanning. Additionally, we establish FundusDCA, a benchmark designed to advance DCA lesion segmentation research and clinical diagnosis of MM, which will be publicly released. Experiments on FundusDCA and two publicly available lesion segmentation benchmarks demonstrate that SBA-Mamba consistently outperforms state-of-the-art (SOTA) methods in terms of lesion segmentation performance and trustworthiness metrics. {In the future, we plan to expand the dataset scale of FundusDCA from different centers, devices, or periods and apply SBA-Mamba to other medical image processing tasks, e.g., medical image classification and lesion detection.}

\section*{References}
\bibliography{bibtex}

\begin{thebibliography}{10}
\providecommand{\url}[1]{#1}
\csname url@samestyle\endcsname
\providecommand{\newblock}{\relax}
\providecommand{\bibinfo}[2]{#2}
\providecommand{\BIBentrySTDinterwordspacing}{\spaceskip=0pt\relax}
\providecommand{\BIBentryALTinterwordstretchfactor}{4}
\providecommand{\BIBentryALTinterwordspacing}{\spaceskip=\fontdimen2\font plus
\BIBentryALTinterwordstretchfactor\fontdimen3\font minus
  \fontdimen4\font\relax}
\providecommand{\BIBforeignlanguage}[2]{{\expandafter\ifx\csname l@#1\endcsname\relax
\typeout{** WARNING: IEEEtran.bst: No hyphenation pattern has been}\typeout{** loaded for the language `#1'. Using the pattern for}\typeout{** the default language instead.}\else
\language=\csname l@#1\endcsname
\fi
#2}}
\providecommand{\BIBdecl}{\relax}
\BIBdecl

\bibitem{ruiz2019myopic}
J.~Ruiz-Medrano, J.~A. Montero, I.~Flores-Moreno, L.~Arias,
  A.~Garc{\'\i}a-Layana, and J.~M. Ruiz-Moreno, ``Myopic maculopathy: current
  status and proposal for a new classification and grading system (atn),''
  \emph{Prog. Retinal Eye Res.}, vol.~69, pp. 80--115, 2019.

\bibitem{niu2024novel}
Y.-N. Niu, H.-L. He, X.-Y. Chen, S.-G. Ling, Z.~Dong, Y.~Xiong, Y.~Qi, and
  Z.-B. Jin, ``A novel grading system for diffuse chorioretinal atrophy in
  pathologic myopia,'' \emph{OPHTHALMOL THER}, vol.~13, no.~5, pp. 1171--1184,
  2024.

\bibitem{DCA_appearance}
B.~A. Holden, T.~R. Fricke, D.~A. Wilson, M.~Jong, K.~S. Naidoo,
  P.~Sankaridurg, T.~Y. Wong, T.~J. Naduvilath, and S.~Resnikoff, ``Global
  prevalence of myopia and high myopia and temporal trends from 2000 through
  2050,'' \emph{Ophthalmology}, vol. 123, no.~5, pp. 1036--1042, 2016.

\bibitem{DCA_appearance_beijing}
H.~H. Liu, L.~Xu, Y.~X. Wang, S.~Wang, Q.~S. You, and J.~B. Jonas, ``Prevalence
  and progression of myopic retinopathy in chinese adults: The beijing eye
  study,'' \emph{Ophthalmology}, vol. 117, no.~9, pp. 1763--1768, 2010.

\bibitem{ronneberger2015unet}
O.~Ronneberger, P.~Fischer, and T.~Brox, ``{U-Net}: Convolutional networks for
  biomedical image segmentation,'' in
  \emph{Proc.Int.Conf.Med.ImageComput.Comput.-AssistedIntervention}, 2015, pp.
  234--241.

\bibitem{valanarasu2022unext}
J.~M.~J. Valanarasu and V.~M. Patel, ``{UNeXt}: {MLP-Based} rapid medical image
  segmentation network,'' in
  \emph{Proc.Int.Conf.Med.ImageComput.Comput.-AssistedIntervention}, 2022, pp.
  23--33.

\bibitem{TBConvL-Net_CNNTrans}
S.~Iqbal, T.~M. Khan, S.~S. Naqvi, A.~Naveed, and E.~Meijering,
  ``{TBConvL-Net}: A hybrid deep learning architecture for robust medical image
  segmentation,'' \emph{PatternRecognit.}, vol. 158, p. 111028, 2025.

\bibitem{TMI_24_ExplicitShapePriors}
X.~You, J.~He, J.~Yang, and Y.~Gu, ``Learning with explicit shape priors for
  medical image segmentation,'' \emph{IEEETrans.Med.Imaging}, vol.~44, no.~2,
  pp. 927--940, 2025.

\bibitem{chen2024transunet}
J.~Chen, J.~Mei, X.~Li, Y.~Lu, Q.~Yu, Q.~Wei, X.~Luo, Y.~Xie, E.~Adeli, Y.~Wang
  \emph{et~al.}, ``{TransUNet}: Rethinking the u-net architecture design for
  medical image segmentation through the lens of transformers,'' \emph{Medical
  Image Analysis}, p. 103280, 2024.

\bibitem{valanarasu2021medT}
J.~M.~J. Valanarasu, P.~Oza, I.~Hacihaliloglu, and V.~M. Patel, ``{Medical
  Transformer}: Gated axial-attention for medical image segmentation,'' in
  \emph{Proc.Int.Conf.Med.ImageComput.Comput.-AssistedIntervention}, 2021, pp.
  36--46.

\bibitem{Cao_2023_swinunet}
H.~Cao, Y.~Wang, J.~Chen, D.~Jiang, X.~Zhang, Q.~Tian, and M.~Wang,
  ``{Swin-Unet}: Unet-like pure transformer for medical image segmentation,''
  in \emph{Eur.Conf.Comput.Vis.Worksh.}, 2023, pp. 205--218.

\bibitem{wang2023xbound}
J.~Wang, F.~Chen, Y.~Ma, L.~Wang, Z.~Fei, J.~Shuai, X.~Tang, Q.~Zhou, and
  J.~Qin, ``{XBound-Former}: Toward cross-scale boundary modeling in
  transformers,'' \emph{IEEETrans.Med.Imaging}, vol.~42, no.~6, pp. 1735--1745,
  2023.

\bibitem{ViTAE_InductiveBias}
Y.~Xu, Q.~ZHANG, J.~Zhang, and D.~Tao, ``{ViTAE}: Vision transformer advanced
  by exploring intrinsic inductive bias,'' in
  \emph{Adv.NeuralInform.Process.Syst.}, vol.~34, 2021, pp. 28\,522--28\,535.

\bibitem{ruan2024vm}
J.~Ruan, J.~Li, and S.~Xiang, ``{VM-UNet}: Vision mamba unet for medical image
  segmentation,'' \emph{ACM Trans. Multimedia Comput. Commun. Appl.}, Sep.
  2025.

\bibitem{liu2024vmamba}
Y.~Liu, Y.~Tian, Y.~Zhao, H.~Yu, L.~Xie, Y.~Wang, Q.~Ye, J.~Jiao, and Y.~Liu,
  ``{VMamba}: Visual state space model,'' in
  \emph{Adv.NeuralInform.Process.Syst.}, vol.~37, 2024, pp. 103\,031--103\,063.

\bibitem{gu2024mamba}
A.~Gu and T.~Dao, ``{Mamba: Linear-Time Sequence Modeling with Selective State
  Spaces},'' in \emph{First Conference on Language Modeling}, 2024.

\bibitem{1D_Scan_irregular_shape}
K.~Han, Y.~Wang, J.~Guo, Y.~Tang, and E.~Wu, ``Vision {GNN}: An image is worth
  graph of nodes,'' in \emph{Adv.NeuralInform.Process.Syst.}, vol.~35, 2022,
  pp. 8291--8303.

\bibitem{xiao2024grootvl}
Y.~Xiao, L.~Song, S.~Huang, J.~Wang, S.~Song, Y.~Ge, X.~Li, and Y.~Shan,
  ``{MambaTree: Tree Topology is All You Need in State Space Model},'' in
  \emph{Adv.NeuralInform.Process.Syst.}, vol.~37, 2024, pp. 75\,329--75\,354.

\bibitem{shi2024multi}
Y.~Shi, M.~Dong, and C.~Xu, ``{Multi-Scale VMamba}: Hierarchy in hierarchy
  visual state space model,'' in \emph{Adv.NeuralInform.Process.Syst.},
  vol.~37, 2024, pp. 25\,687--25\,708.

\bibitem{guo2025mambairv2}
H.~Guo, Y.~Guo, Y.~Zha, Y.~Zhang, W.~Li, T.~Dai, S.-T. Xia, and Y.~Li,
  ``{MambaIRv2}: Attentive state space restoration,'' in
  \emph{IEEEConf.Comput.Vis.PatternRecog.}, June 2025, pp. 28\,124--28\,133.

\bibitem{fu_2019_PALM}
H.~Fu, F.~Li, J.~I. Orlando, H.~Bogunovic, X.~Sun, J.~Liao, Y.~Xu, S.~Zhang,
  and X.~Zhang, ``{iChallenge-PALM}: Pathologic myopia challenge,'' 2019.

\bibitem{hemelings2021pathological}
R.~Hemelings, B.~Elen, M.~B. Blaschko, J.~Jacob, I.~Stalmans, and P.~De~Boever,
  ``Pathological myopia classification with simultaneous lesion segmentation
  using deep learning,'' \emph{Computer Methods and Programs in Biomedicine},
  vol. 199, p. 105920, 2021.

\bibitem{li2024wsrfnet}
X.~Li and X.~Wu, ``{WSRFNet}: wavelet-based scale-specific recurrent feedback
  network for diabetic retinopathy lesion segmentation,'' in
  \emph{Int.JointConf.Artif.Intell.}, 2024, pp. 1038--1046.

\bibitem{10871930}
H.~Ye, X.~Zhang, Y.~Hu, H.~Fu, and J.~Liu, ``Vsr-net: Vessel-like structure
  rehabilitation network with graph clustering,'' \emph{IEEE Transactions on
  Image Processing}, vol.~34, pp. 1090--1105, 2025.

\bibitem{yang2025structural}
B.~Yang, X.~Zhang, H.~Zhang, S.~Li, R.~Higashita, and J.~Liu, ``Structural
  uncertainty estimation for medical image segmentation,'' \emph{Medical Image
  Analysis}, vol. 103, p. 103602, 2025.

\bibitem{11186285}
J.~Chen, H.~Duan, X.~Zhang, B.~Gao, V.~Grau, and J.~Han, ``From gaze to
  insight: Bridging human visual attention and vision language model
  explanation for weakly-supervised medical image segmentation,'' \emph{IEEE
  Transactions on Medical Imaging}, vol.~45, no.~3, pp. 1051--1061, 2026.

\bibitem{zhou2018unet++}
Z.~Zhou, M.~M. Rahman~Siddiquee, N.~Tajbakhsh, and J.~Liang, ``{UNet++}: A
  nested {U-Net} architecture for medical image segmentation,'' in
  \emph{Proc.Int.Conf.Med.ImageComput.Comput.-AssistedIntervention}, 2018, pp.
  3--11.

\bibitem{AAU-Net}
G.~Chen, L.~Li, Y.~Dai, J.~Zhang, and M.~H. Yap, ``{AAU-Net}: An adaptive
  attention u-net for breast lesions segmentation in ultrasound images,''
  \emph{IEEETrans.Med.Imaging}, vol.~42, no.~5, pp. 1289--1300, 2023.

\bibitem{chen2024esknet}
G.~Chen, L.~Zhou, J.~Zhang, X.~Yin, L.~Cui, and Y.~Dai, ``Esknet: An enhanced
  adaptive selection kernel convolution for ultrasound breast tumors
  segmentation,'' \emph{Expert Systems with Applications}, vol. 246, p. 123265,
  2024.

\bibitem{zhu_2024_CNNTrans}
L.~Zhu, X.~Wang, W.~Zhang, and R.~Lau, ``Revisiting the integration of
  convolution and attention for vision backbone,'' in
  \emph{Adv.NeuralInform.Process.Syst.}, vol.~37, 2024, pp. 42\,941--42\,964.

\bibitem{He_2023_H2Former}
A.~He, K.~Wang, T.~Li, C.~Du, S.~Xia, and H.~Fu, ``{H2Former}: An efficient
  hierarchical hybrid transformer for medical image segmentation,''
  \emph{IEEETrans.Med.Imaging}, vol.~42, no.~9, pp. 2763--2775, 2023.

\bibitem{SAM}
A.~Kirillov, E.~Mintun, N.~Ravi, H.~Mao, C.~Rolland, L.~Gustafson, T.~Xiao,
  S.~Whitehead, A.~C. Berg, W.-Y. Lo, P.~Dollár, and R.~Girshick, ``Segment
  anything,'' in \emph{2023 IEEE/CVF International Conference on Computer
  Vision (ICCV)}, 2023, pp. 3992--4003.

\bibitem{ma2024medSAM}
J.~Ma, Y.~He, F.~Li, L.~Han, C.~You, and B.~Wang, ``Segment anything in medical
  images,'' \emph{Nature communications}, vol.~15, no.~1, p. 654, 2024.

\bibitem{ICLR2025_SAM2}
N.~Ravi, V.~Gabeur, Y.-T. Hu, R.~Hu, C.~Ryali, T.~Ma, H.~Khedr, R.~R\"{a}dle,
  C.~Rolland, L.~Gustafson, E.~Mintun, J.~Pan, K.~V. Alwala, N.~Carion, C.-Y.
  Wu, R.~Girshick, P.~Dollar, and C.~Feichtenhofer, ``Sam 2: Segment anything
  in images and videos,'' in \emph{International Conference on Learning
  Representations}, Y.~Yue, A.~Garg, N.~Peng, F.~Sha, and R.~Yu, Eds., vol.
  2025, 2025, pp. 28\,085--28\,128.

\bibitem{gui_2025_s3mamba}
G.~Wang, Y.~Li, W.~Chen, M.~Ding, W.~P. Cheah, R.~Qu, J.~Ren, and L.~Shen,
  ``{S³-Mamba: Small-Size-Sensitive Mamba for Lesion Segmentation},''
  \emph{Proc.AAAIConf.Artif.Intell.}, vol.~39, no.~7, pp. 7655--7664, Apr.
  2025.

\bibitem{yang2024plainmamba}
C.~Yang, Z.~Chen, M.~Espinosa, L.~Ericsson, Z.~Wang, J.~Liu, and E.~J. Crowley,
  ``{PlainMamba}: Improving non-hierarchical mamba in visual recognition,'' in
  \emph{Proc.Brit.Mach.Vis.Conf.}, 2024.

\bibitem{huang2024localmamba}
T.~Huang, X.~Pei, S.~You, F.~Wang, C.~Qian, and C.~Xu, ``{LocalMamba}: Visual
  state space model with windowed selective scan,'' in
  \emph{Eur.Conf.Comput.Vis.Worksh.}, 2025, pp. 12--22.

\bibitem{Zhu_2025TMI_CCViM}
Y.~Zhu, D.~Zhang, Y.~Lin, Y.~Feng, and J.~Tang, ``Merging context clustering
  with visual state space models for medical image segmentation,''
  \emph{IEEETrans.Med.Imaging}, vol.~44, no.~5, pp. 2131--2142, 2025.

\bibitem{zhang2026switch}
Z.~Zhang, Q.~Ma, T.~Zhang, J.~Chen, H.~Zheng, and W.~Gao, ``{Switch-UMamba}:
  Dynamic scanning vision mamba unet for medical image segmentation,''
  \emph{Medical Image Analysis}, vol. 107, p. 103792, 2026.

\bibitem{Liu_2025_DefMamba}
L.~Liu, M.~Zhang, J.~Yin, T.~Liu, W.~Ji, Y.~Piao, and H.~Lu, ``{DefMamba:
  Deformable Visual State Space Model},'' in
  \emph{IEEEConf.Comput.Vis.PatternRecog.}, June 2025, pp. 8838--8847.

\bibitem{cai2023efficientvit}
H.~Cai, J.~Li, M.~Hu, C.~Gan, and S.~Han, ``{EfficientViT}: Lightweight
  {Multi-Scale} attention for {High-Resolution} dense prediction,'' in
  \emph{Int.Conf.Comput.Vis.}, October 2023, pp. 17\,302--17\,313.

\bibitem{woo2018cbam}
S.~Woo, J.~Park, J.-Y. Lee, and I.~S. Kweon, ``{CBAM}: Convolutional block
  attention module,'' in \emph{Eur.Conf.Comput.Vis.}, September 2018, pp.
  3--19.

\bibitem{gutman2016skin}
D.~Gutman, N.~C. Codella, E.~Celebi, B.~Helba, M.~Marchetti, N.~Mishra, and
  A.~Halpern, ``{Skin Lesion Analysis toward Melanoma Detection: A Challenge at
  the International Symposium on Biomedical Imaging (ISBI) 2016, hosted by the
  International Skin Imaging Collaboration (ISIC)},'' \emph{arXiv preprint
  arXiv:1605.01397}, 2016.

\bibitem{mendoncca_2013_ph2Dataset}
T.~Mendon{\c{c}}a, P.~M. Ferreira, J.~S. Marques, A.~R. Marcal, and J.~Rozeira,
  ``{PH2}-a dermoscopic image database for research and benchmarking,'' in
  \emph{EMBC}, 2013, pp. 5437--5440.

\bibitem{Xu_2024_SkinFormer}
R.~Xu, C.~Wang, J.~Zhang, S.~Xu, W.~Meng, and X.~Zhang, ``{SkinFormer}:
  Learning statistical texture representation with transformer for skin lesion
  segmentation,'' \emph{IEEEJ.Biomed.HealthInform.}, vol.~28, no.~10, pp.
  6008--6018, 2024.

\bibitem{Lee_2025_EfficientViM}
S.~Lee, J.~Choi, and H.~J. Kim, ``{EfficientViM: Efficient Vision Mamba with
  Hidden State Mixer based State Space Duality},'' in
  \emph{IEEEConf.Comput.Vis.PatternRecog.}, June 2025, pp. 14\,923--14\,933.

\bibitem{Hatamizadeh_2025_MambaVision}
A.~Hatamizadeh and J.~Kautz, ``{MambaVision: A Hybrid Mamba-Transformer Vision
  Backbone},'' in \emph{IEEEConf.Comput.Vis.PatternRecog.}, June 2025, pp.
  25\,261--25\,270.

\bibitem{shaker2025groupmamba}
A.~Shaker, S.~T. Wasim, S.~Khan, J.~Gall, and F.~S. Khan, ``{GroupMamba:
  Efficient Group-Based Visual State Space Model},'' in
  \emph{IEEEConf.Comput.Vis.PatternRecog.}, June 2025, pp. 14\,912--14\,922.

\bibitem{He_2025_Samba}
J.~He, K.~Fu, X.~Liu, and Q.~Zhao, ``{Samba: A Unified Mamba-based Framework
  for General Salient Object Detection},'' in
  \emph{IEEEConf.Comput.Vis.PatternRecog.}, June 2025, pp. 25\,314--25\,324.

\bibitem{wu2020automated}
H.~Wu, J.~Pan, Z.~Li, Z.~Wen, and J.~Qin, ``Automated skin lesion segmentation
  via an adaptive dual attention module,'' \emph{IEEETrans.Med.Imaging},
  vol.~40, no.~1, pp. 357--370, 2020.

\end{thebibliography}

\end{document}